\documentclass[11pt]{article}
\PassOptionsToPackage{table}{xcolor}
\usepackage[preprint]{acl}
\usepackage{times,latexsym}
\usepackage[T1]{fontenc}
\usepackage[utf8]{inputenc}
\usepackage{microtype,graphicx,booktabs,amsmath,amssymb,tabularx}
\usepackage{enumitem}
\setlist[itemize]{leftmargin=*,topsep=3pt,itemsep=2pt,parsep=0pt}
\newcommand{\method}{\textsc{P2C}}
\newcommand{\idle}{\texttt{idle}}
\newcommand{\prep}{\texttt{prep}}
\newcommand{\commit}{\texttt{commit}}
\newcommand{\cancel}{\texttt{cancel}}
\newcommand{\KL}{D_{\mathrm{KL}}}
\newcommand{\sg}{\operatorname{sg}}

\title{Prepare to Commit: Learning When to Respond\\in Streaming Video by Supervising Silent Actions}
\author{%
  Wenxuan Zhao\textsuperscript{\mdseries 1,2,5},\quad
  Xiaokun Feng\textsuperscript{\mdseries 1,2},\quad
  Rongkang Wang\textsuperscript{\mdseries 1,2,5}\\
  \bfseries Zhongyu Shi\textsuperscript{\mdseries 3},\quad
  Chusen Li\textsuperscript{\mdseries 4},\quad
  Kaiqi Huang\textsuperscript{\mdseries 1,2\textdagger}\\[3pt]
  {\normalfont\normalsize
   \textsuperscript{1}Institute of Automation, Chinese Academy of Sciences\quad
   \textsuperscript{2}University of Chinese Academy of Sciences}\\
  {\normalfont\normalsize
   \textsuperscript{3}Peking University\quad
   \textsuperscript{4}Fudan University\quad
   \textsuperscript{5}Zhongguancun Academy}\\[2pt]
  {\normalfont\normalsize
   \href{mailto:zhaowenxuan2026@ia.ac.cn}{\textcolor{black}{zhaowenxuan2026@ia.ac.cn}}\quad
   \href{mailto:kaiqi.huang@nlpr.ia.ac.cn}{\textcolor{black}{kaiqi.huang@nlpr.ia.ac.cn}}}\\
  {\normalfont\small\textsuperscript{\textdagger}Corresponding author}%
}
\hypersetup{pdfauthor={Wenxuan Zhao, Xiaokun Feng, Rongkang Wang, Zhongyu Shi, Chusen Li, Kaiqi Huang}}
\begin{document}
\maketitle
\begin{abstract}
If an event never occurs, a model that prepares and then cancels receives the same binary timing labels as one that simply waits. Even a fine-grained label can become invalid when the model departs from the reference trajectory. We introduce Prepare to Commit (P2C), a framework for supervising silent actions in streaming video. Its four-state controller can wait, prepare a response, or cancel that preparation. Only \commit{} triggers an answer. During on-policy self-distillation (OPSD), we recompute targets from visual annotations and the student's own action history. Given the target and evidence, the model acts as its own teacher. The unhinted student matches the teacher's distribution over legal actions. Across LiveProBench, Omni-MMI, and IPI Bench, P2C-OPSD outperforms continued supervised fine-tuning of the same controller on all eight timing metrics. Distillation also outperforms fitting the recomputed targets directly on six of these metrics. State-guided frame selection and single-pass action decoding reduce median controller latency by 31.7\% relative to full-window inference.
\mbox{Code is available at} {\urlstyle{same}\url{https://github.com/Zenithwaltzxystus/Prepare-to-Commit}}.

\end{abstract}
\section{Introduction}
\label{sec:intro}
In proactive video interaction, users specify what to report, often well before an event occurs. The model must monitor the stream and decide when the evidence warrants a response.

\begin{figure}[t]
\centering
\includegraphics[width=\columnwidth,trim={203.88364bp 67.18578bp 283.47636bp 102.25525bp},clip]{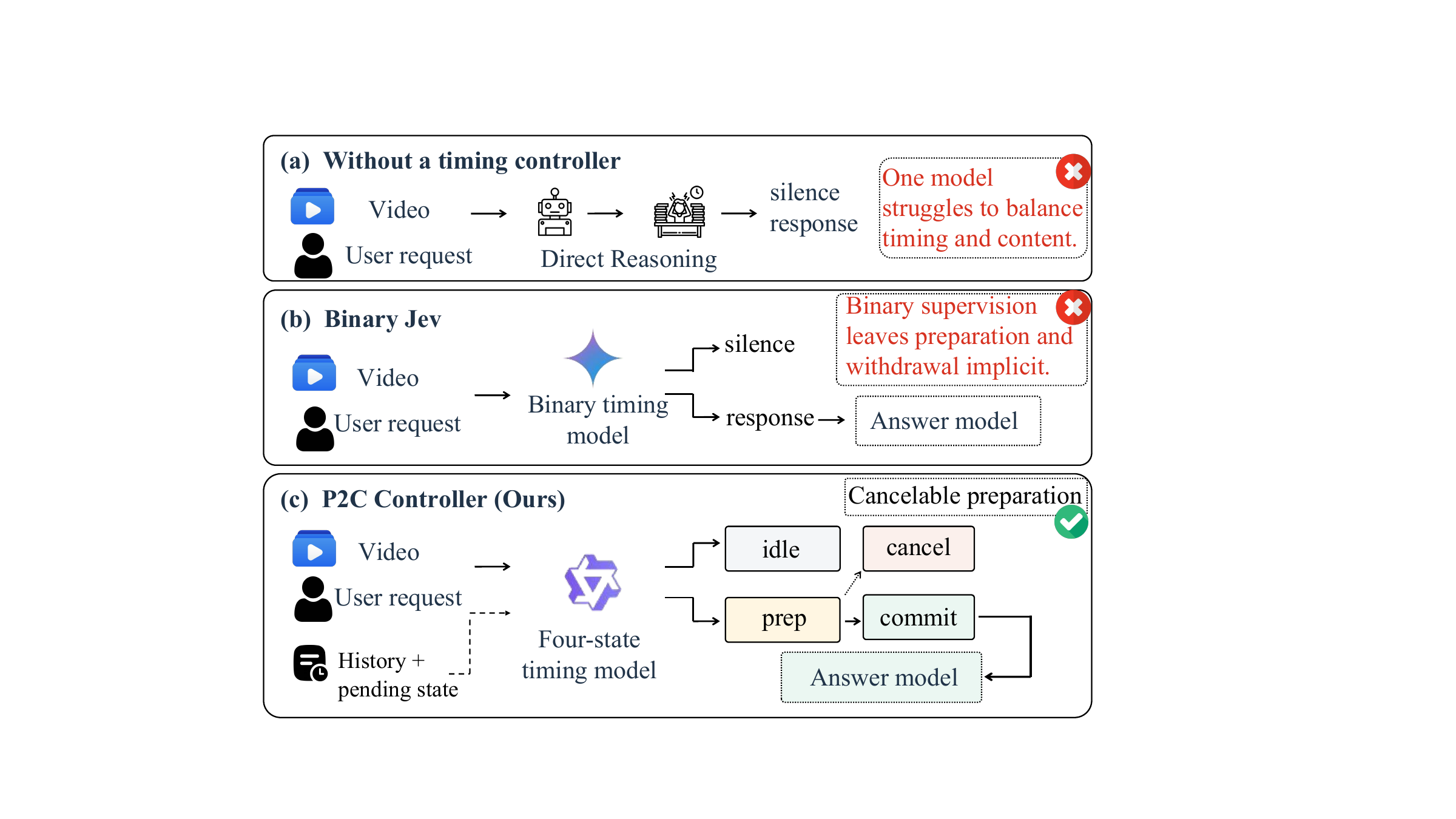}
\caption{Models can decide when and what to say jointly (a) or delegate timing to a binary controller (b). The P2C Controller (c) can prepare and cancel silently or commit directly.}
\label{fig:comparison}
\end{figure}

Omni-modal models such as Qwen3-Omni process speech and video together \citep{qwen3omni2025}. Full-duplex models such as MiniCPM-o~4.5 can issue reminders while continuing to watch and listen \citep{minicpmo2026}. Two common designs differ in how they decide when to intervene in a video stream. In MMDuet2, a single model learns both response timing and content through multi-turn reinforcement learning \citep{duet2}. ProAgent delegates timing to StreamingJev, a controller that decides when to trigger a separate answer model \citep{yang2026proactive}.

Binary labels specify whether to respond. In our OV21 training split, 94.6\% call for silence. Waiting, preparing a response, and canceling that preparation are all \emph{silent actions}. A silence label constrains only their total probability. When preparation is pending, shifting probability from cancellation to waiting leaves the binary loss unchanged.

Recent work distinguishes standby from silence in video monitoring \citep{efficientstream2026} and models preparation and cancellation in tool handovers \citep{evibridge}. Even with a richer action space, a fixed label for each video prefix can become invalid when the model departs from the reference trajectory. Consider a person who lifts a kettle over a cup and then sets it down without pouring. A controller that prepared an alert should cancel it. One that waited has nothing to cancel.

We introduce Prepare to Commit (\method{}), a framework that supervises silent actions in streaming video (Figure~\ref{fig:comparison}). We annotate the visual evidence once at each reviewed moment, then derive the target action from that evidence and the 4B controller's own history.

We train the controller through on-policy self-distillation (OPSD) \citep{opsd}. Live-OPSD samples the current reply from Qwen3-Omni while keeping earlier dialogue turns fixed \citep{liveopsd}. In \method{}, the student also generates the action history used to compute its next target. If it waits when it should cancel, preparation remains pending. Recomputing the target reveals this error even though the student correctly remains silent. We prioritize such errors for distillation. Given the target and supporting evidence, the same model acts as the teacher. The student learns to match the teacher's action distribution without this hint.

With the four-state action space held fixed, P2C-OPSD outperforms continued supervised fine-tuning on all eight timing metrics across LiveProBench, Omni-MMI, and IPI Bench. On Omni-MMI Proactive Alerting, it issues one fewer alert yet delivers 16 more on time.

Our contributions are threefold.
\begin{itemize}
\item We formulate response timing as a sequential decision problem with two levels of supervision. Binary labels specify when to respond. At reviewed moments, visual evidence and action history specify what to do while silent.
\item We recompute targets on student trajectories to detect missed cancellations and guide self-distillation. With the same target and selection rules, distilling action distributions outperforms fitting hard labels on six of eight metrics.
\item We use the preparation state to retain key frames and start bounded speculative prefill. Cancellation invalidates the prepared prefix. State-guided frame selection and single-pass action decoding reduce median controller latency by 31.7\% relative to full-window inference.
\end{itemize}

\section{Related Work}
\label{sec:related}
\paragraph{Response timing in streaming video.}
Timing supervision ranges from dialogue and commentary aligned with video \citep{duet,livecc} to synthetic image streams with exact reply times \citep{mirage2026}. Dispider, StreamBridge, and ProAgent separate monitoring from answer generation \citep{qian2025dispider,wang2025streambridge,yang2026proactive}. EfficientStream corrects early and late responses while retaining those mistakes in the training history \citep{efficientstream2026}. EviBridge uses predictive visual features to track whether a tool handover is imminent or has been called off \citep{evibridge}. We study how to supervise preparation and withdrawal when most examples specify only whether to respond.

\paragraph{Supervision on student trajectories.}
DAgger queries an expert at states the learner visits \citep{ross2011dagger}. On-policy distillation trains on the student's own sequences \citep{gkd,opd}. In self-distillation, the teacher can draw on solutions or feedback \citep{opsd,sdpo}. U-OPSD uses agreement across rollouts \citep{uopsd2026}, while B-OPSD trains the teacher ahead of the student \citep{bopsd2026}. For streaming video, Live-OPSD prioritizes disagreements about whether to respond and distills token distributions along student-generated continuations \citep{liveopsd}. We distill a distribution over legal actions at each selected decision. The student's preceding actions determine both which actions are legal and which one the reviewed evidence supports.

\paragraph{Efficient streaming inference.}
Continuous monitoring incurs a cost even during silence. ReKV and StreamingVLM reuse cached context \citep{rekv,streamingvlm}, while TimeChat-Online and DyCoke reduce visual redundancy \citep{timechatonline,dycoke}. LiveStar decides whether to respond in one pass \citep{livestar}. The P2C Controller retains frames around the onset of preparation and scores four actions in one projection. Answer prefill adds a separate delay. Stream2LLM overlaps prefill with context retrieval \citep{bachkaniwala2026stream2llm}. For proactive alerts, the anticipated event may never occur. \method{} therefore caps prefill before commitment and discards the prepared prefix on cancellation.

\section{Prepare to Commit}
\label{sec:method}
\begin{figure*}[t]
\centering
\includegraphics[width=\textwidth,trim={93.92000bp 3.85137bp 93.92000bp 5.42165bp},clip]{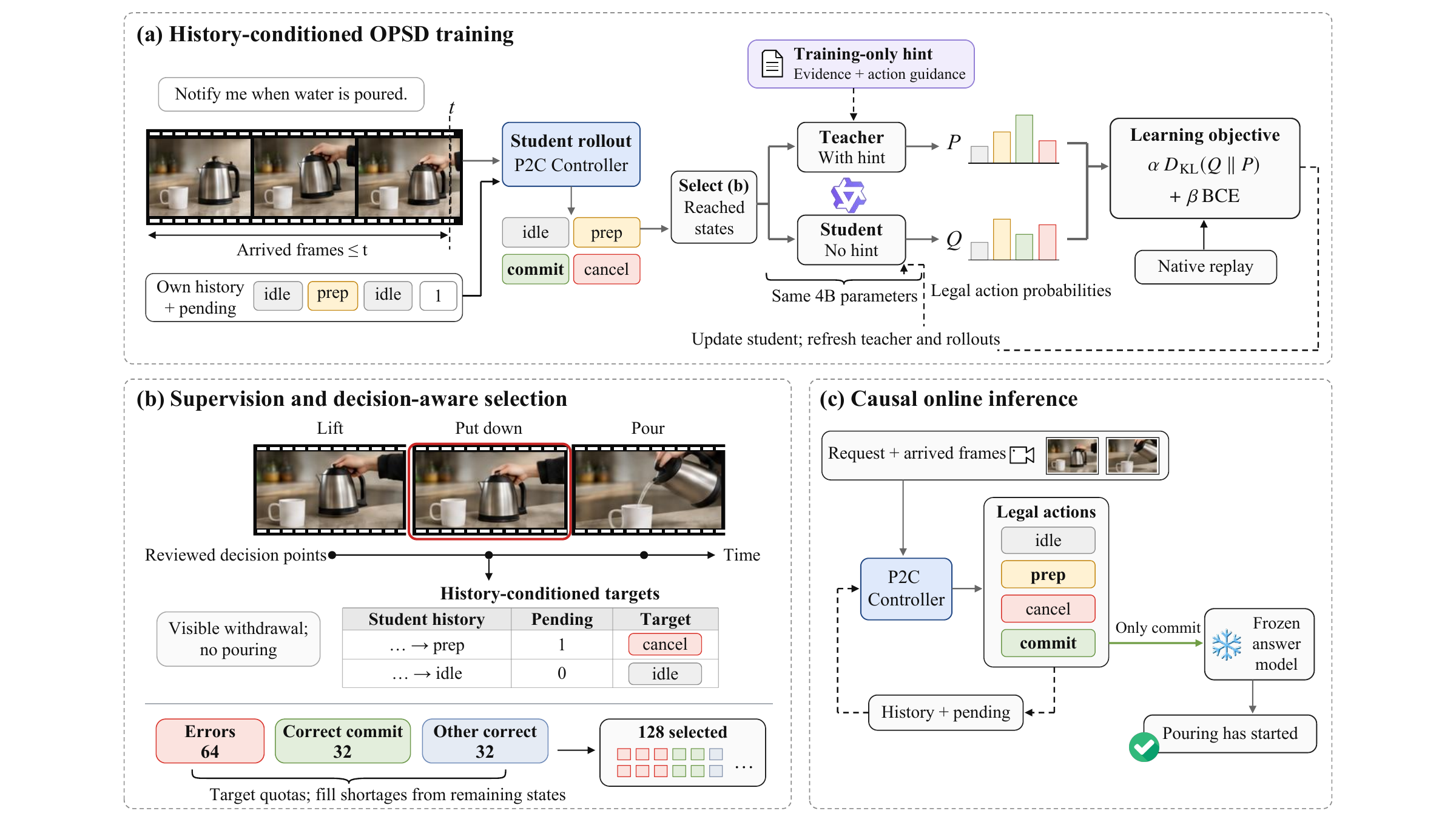}
\caption{How action history changes supervision. (a) The student generates its own history. Each loss is averaged over its own batch. (b) Putting down the kettle without pouring calls for \cancel{} only if preparation is pending. This distinction guides sample selection and the teacher's hint. (c) Only \commit{} authorizes an answer.}
\label{fig:pipeline}
\end{figure*}

The P2C Controller can start preparing an answer before it commits to speaking. It can also withdraw that preparation as new evidence arrives. We use the controller's action history to assign a target to each reviewed observation (Figure~\ref{fig:pipeline}) and to schedule computation before commitment (Figure~\ref{fig:efficiency}).

\subsection{Four-state response timing}
Following ProAgent's Jev-style separation of timing and answer generation \citep{yang2026proactive}, we pair the controller with a frozen Worker. At time $t$, the controller observes
\begin{equation}
 s_t=(q,V_{\leq t},H_{<t},b_t),\qquad b_t\in\{0,1\},
 \label{eq:state}
\end{equation}
where $q$ is the request, $V_{\leq t}$ the video prefix, and $H_{<t}$ the controller's prior actions. The bit $b_t$ records whether preparation is pending. It starts at zero and evolves with action $a_t$ according to
\begin{equation}
 b_{t+1}=\begin{cases}
 1,&a_t=\prep,\\
 0,&a_t\in\{\commit,\cancel\},\\
 b_t,&a_t=\idle.
 \end{cases}
 \label{eq:pending}
\end{equation}
Only \commit{} authorizes the Worker to answer. While silent, the controller can wait (\idle{}), start or maintain preparation (\prep{}), or cancel it while keeping the request active (\cancel{}). The legal set $\mathcal A_t$ contains all four actions when $b_t=1$ and excludes only \cancel{} when $b_t=0$. Direct commitment is always legal.

We initialize the controller from the public Qwen3.5-4B checkpoint \citep{qwen35}. Its trainable parameters $\theta$ consist of language-side LoRA adapters \citep{lora} and four action rows tied between the input embeddings and output projection. Given the final hidden state $h_t\in\mathbb R^d$ and action matrix $W_{\mathcal A}\in\mathbb R^{4\times d}$, we compute
\begin{equation}
 \pi_\theta(\cdot\mid s_t)=\operatorname{softmax}(W_{\mathcal A}h_t+m_t).
 \label{eq:policy}
\end{equation}
The mask $m_t$ is zero on $\mathcal A_t$ and $-\infty$ elsewhere. We take the legal argmax at inference.

\subsection{Learning from partial action labels}
A silence label rules out \commit{} but leaves several actions possible. Let $\mathcal Y_t\subseteq\mathcal A_t$ contain all actions compatible with the label. Supervised fine-tuning (SFT) minimizes the negative log probability of this set
\begin{equation}
 \ell(s_t,\mathcal Y_t)=-\log\!\sum_{a\in\mathcal Y_t}\pi_\theta(a\mid s_t).
 \label{eq:partial-label}
\end{equation}
For native timing labels, $\mathcal Y_t$ is $\{\commit\}$ for a response and $\mathcal A_t\setminus\{\commit\}$ for silence. The resulting binary loss $\ell_{\rm bin}$ is unchanged by any redistribution of probability among legal silent actions.

At reviewed times, the event phase and reference history specify one action $\bar a_t$. Setting $\mathcal Y_t=\{\bar a_t\}$ gives four-state cross-entropy $\ell_4$. In initial SFT, we sample from $\mathcal D_{\rm rev}$ with probability $p=0.1$ and from $\mathcal D_{\rm nat}$ otherwise. Both use reference histories (Appendix~\ref{app:training}). The expected loss is
\begin{equation}
 \mathcal L_{\rm SFT}=(1-p)\,\mathbb E_{\mathcal D_{\rm nat}}[\ell_{\rm bin}]
             +p\,\mathbb E_{\mathcal D_{\rm rev}}[\ell_4].
 \label{eq:sft}
\end{equation}

\subsection{OPSD on student action histories}
The reference action $\bar a_t$ may be wrong once the student deviates from the reference history. The legality mask forbids \cancel{} when the student never prepared. It cannot detect a missed cancellation because \idle{} remains legal even when preparation is pending (Figure~\ref{fig:pipeline}(b)).

\paragraph{Recompute the target.}
At update $k$, we roll out the unhinted student at reviewed times. We hold the evidence and event metadata $e_t$ fixed. Both the policy and the annotation rule $\mathcal R$ use the student's history \emph{before} decision $t$,
\begin{equation}
 \begin{aligned}
 a_t^{(k)}&\sim\pi_{\theta_k}(\cdot\mid s_t^{(k)}),\\
 a_t^{*}&=\mathcal R(q,e_t,H_{<t}^{(k)}),\\
 H_{\leq t}^{(k)}&=H_{<t}^{(k)}\mathbin{\oplus}(t,a_t^{(k)}).
 \end{aligned}
 \label{eq:rollout-target}
\end{equation}
Here $\oplus$ appends the sampled action to the history. Even a premature \commit{} closes a once-only request. For recurring events, it suppresses repeats within the same occurrence (Appendix~\ref{app:formal-targets}).

\paragraph{Select decisions.}
We adapt decision-aware selection (DAS) \citep{liveopsd} to count any $a_t^{(k)}\ne a_t^*$ as an error, including disagreements between silent actions. Each batch $\mathcal S_k$ targets 64 errors, 32 correct commits, and 32 other correct decisions. We prioritize preparation and withdrawal errors and balance false and missed commits (Appendix~\ref{app:update-order}).

\paragraph{Guide the teacher.}
The same target $a_t^*$ and supporting evidence form a training-only hint $\xi_t$. For each selected state, we evaluate the current model with and without the hint \citep{opsd,liveopsd},
\begin{equation}
 \begin{aligned}
 P_{k,t}&=\sg[\pi_{\theta_k}(\cdot\mid s_t^{(k)},\xi_t)],\\
 Q_{\theta,t}&=\pi_\theta(\cdot\mid s_t^{(k)}).
 \end{aligned}
 \label{eq:teacher-student}
\end{equation}
The teacher and student share parameters $\theta_k$ and legal actions $\mathcal A_t$. The operator $\sg$ stops teacher gradients. Even for the same $a_t^*$, the teacher can assign different probabilities to alternative actions. Reverse KL weights each log ratio by the probability the unhinted student assigns to that action,
\begin{equation}
 \ell_{\rm R}(t)=\sum_{a\in\mathcal A_t}Q_{\theta,t}(a)
       \log\frac{Q_{\theta,t}(a)}{P_{k,t}(a)}.
 \label{eq:reverse-kl}
\end{equation}
We pair the 128 selected decisions with 128 native examples $(s,y)\in\mathcal B_k$ for binary replay,
\begin{align}
 \mathcal L_{\rm OPSD}={}&\frac{\alpha}{|\mathcal S_k|}\sum_{t\in\mathcal S_k}\ell_{\rm R}(t)\nonumber\\
 &+\frac{\beta}{|\mathcal B_k|}\sum_{(s,y)\in\mathcal B_k}\ell_{\rm bin}(s,y).
 \label{eq:opsd}
\end{align}
We set $\alpha=0.2$ and $\beta=1.8$ to preserve the $9{:}1$ native-to-reviewed weighting in Equation~\ref{eq:sft} despite equal batch sizes. After each student update, we refresh histories, selection, and teacher scores.

\begin{figure*}[t]
\centering
\includegraphics[width=\textwidth,trim={98.63273bp 33.68659bp 98.63273bp 2.80452bp},clip]{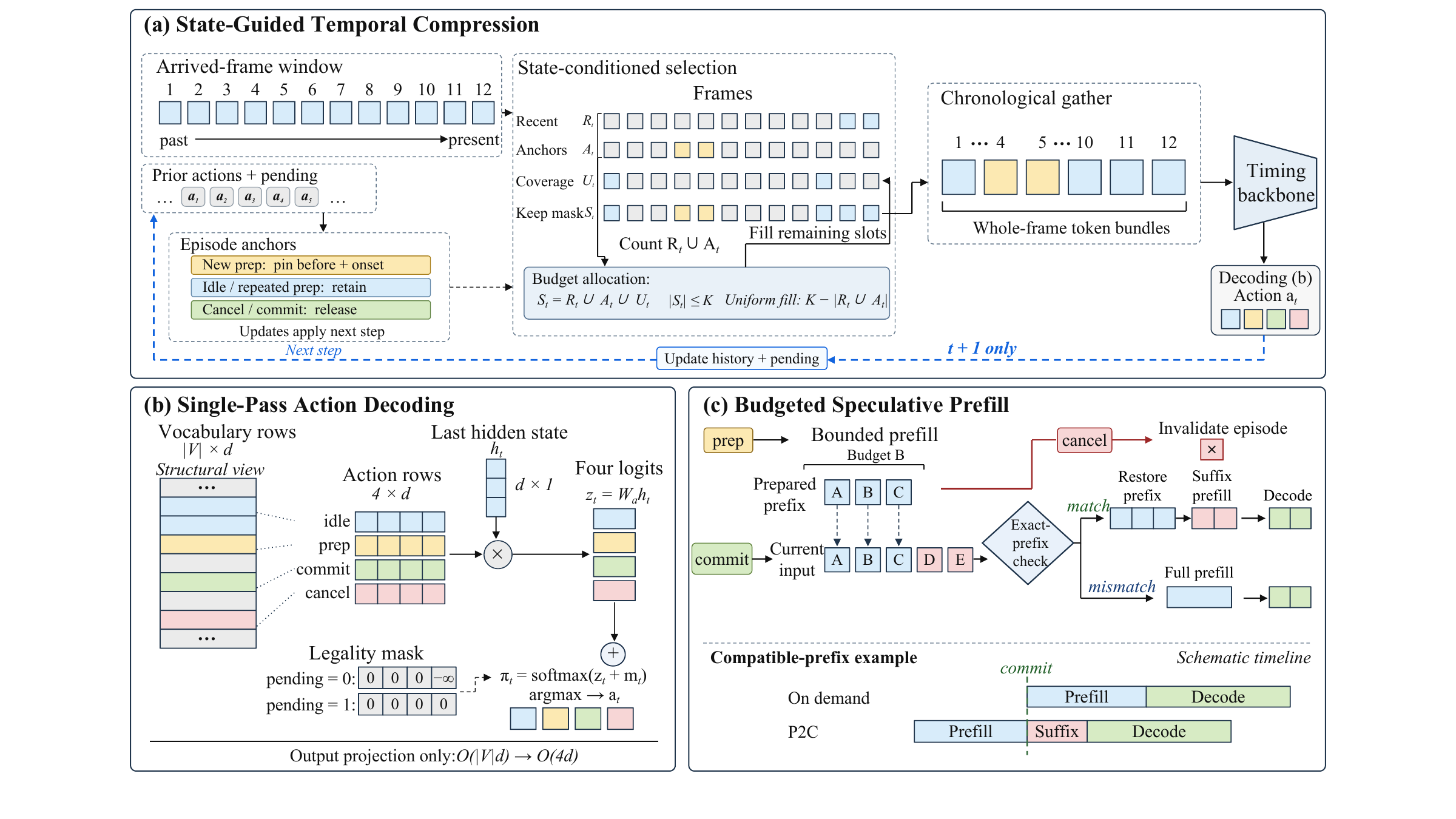}
\caption{Computation before and after commitment. (a) SGTC retains frames around the onset of preparation. (b) SPAD scores the four actions directly. (c) BSP prepares a bounded prefix and reuses it only if it matches the Worker's input at commitment. Counts and timelines are schematic.}
\label{fig:efficiency}
\end{figure*}

\subsection{Efficient streaming inference}
\label{sec:execution}
At each decision, the controller selects frames and scores four actions. While preparation is pending, the controller retains frames around its onset and the Worker can begin prefill before commitment (Figure~\ref{fig:efficiency}).

\paragraph{State-Guided Temporal Compression.}
With uniform sampling, the controller can lose the frames that prompted preparation. SGTC reserves the two newest frames $R_t$ of the current window $\mathcal W_t$. While preparation is pending, we also reserve the frame at its onset and the preceding frame, if available. These anchors form the set $A_t$, which is empty otherwise. Let $C_t=R_t\cup A_t$. Given a budget of $K\geq4$ frames, we keep $k_t=\min(K,|\mathcal W_t|)$ frames with indices
\begin{equation}
 S_t=C_t\cup\operatorname{Unif}_{k_t-|C_t|}(\mathcal W_t\setminus C_t).
 \label{eq:sgtc}
\end{equation}
Here $\operatorname{Unif}_j$ fills $j$ slots deterministically at uniform intervals. We pass the selected frames in chronological order with all their visual tokens. The first \prep{} sets anchors for subsequent decisions. Repeated \prep{} and \idle{} preserve them until commitment, cancellation, or expiry.

\paragraph{Single-Pass Action Decoding.}
Equation~\ref{eq:policy} requires only four logits. Let $I_{\mathcal A}$ index the action rows in the vocabulary matrix $W_{\rm vocab}$. SPAD selects these rows before projecting $h_t$, using the identity
\begin{equation}
 z_t=W_{\mathcal A}h_t=[W_{\rm vocab}h_t]_{I_{\mathcal A}}.
 \label{eq:spad}
\end{equation}
For identical $h_t$ and mask, both routes give the same legal distribution in exact arithmetic. Both use one backbone pass. SPAD reduces only the output projection cost, from $O(N_{\rm vocab}d)$ to $O(4d)$ for vocabulary size $N_{\rm vocab}$. SGTC can change the decision because it changes the input frames.

\paragraph{Budgeted Speculative Prefill.}
An anticipated event may never occur. On \prep{}, BSP asks the Worker to prefill a stable input prefix of at most $B$ tokens per episode. If the Worker is busy, preparation can remain pending without a cache. Repeated \prep{} preserves existing work or retries a skipped request. Cancellation invalidates the cache immediately and stops work at the next chunk boundary.

At commitment, the Worker stops speculation and checks the completed cache $c_t$ against its actual input $x_t$. Let $n_t$ count cached positions, with $n_t=0$ if unavailable. The reusable length is
\begin{equation}
 r_t=n_t\,\mathbf1[\nu(c_t,x_t)=1],\qquad 0\leq n_t\leq B.
 \label{eq:bsp}
\end{equation}
The predicate $\nu$ requires a valid episode and an exact prefix match, including the model, session, positions, and visual inputs. A hit leaves only the suffix to prefill. A mismatch or absent cache triggers full prefill. Reuse can reduce post-commit waiting even when total computation increases (Appendix~\ref{app:execution-algorithms}).

\section{Experiments}
\label{sec:setup}
Can the P2C Controller avoid premature alerts and still respond when the event occurs?
\begin{table*}[t]
\centering
\begingroup
\small
\setlength{\tabcolsep}{4pt}
\renewcommand{\arraystretch}{1.08}
\definecolor{PtwoCSFTGray}{HTML}{F0F0F0}
\definecolor{PtwoCOPSDSoftBlue}{HTML}{E8F1FA}
\begin{tabularx}{\textwidth}{l*{8}{>{\raggedleft\arraybackslash}X}}
\toprule
& \multicolumn{5}{c}{LiveProBench}
& \multicolumn{2}{c}{Omni-MMI}
& IPI Bench \\
\cmidrule(lr){2-6}\cmidrule(lr){7-8}\cmidrule(l){9-9}
System & ES$\uparrow$ & OR$\uparrow$ & WR$\uparrow$
& AA$\uparrow$ & SS$\uparrow$ & PA$\uparrow$
& PT$\uparrow$ & PT$\uparrow$ \\
\midrule
\multicolumn{9}{l}{\textit{Open-source models}} \\
Qwen3.5-9B          & 66.45 & 63.30 & 61.25 & 64.71 & 36.96 & 38.00 & 77.00 & 17.90 \\
MiniCPM-V-4.5       & 48.56 & 22.94 & 11.25 & 57.56 & 9.78  & 28.00 & 67.00 & 13.27 \\
InternVL3.5-8B      & 46.88 & 44.50 & 36.25 & 28.99 & 32.61 & 21.00 & 56.00 & 7.72  \\
Qwen3.8-27B         & 64.78 & 70.18 & \textbf{68.75} & 65.55 & 53.26 & 28.00 & 49.50 & 18.11 \\
Gemma-3-27B-IT      & 67.02 & 51.83 & 40.00 & 55.88 & 22.83 & 35.50 & 36.00 & 40.33 \\
InternVL2.5-26B     & 65.31 & 53.21 & 40.00 & 53.36 & 28.26 & 29.50 & 53.50 & 38.68 \\
\midrule
\multicolumn{9}{l}{\textit{Streaming/proactive methods}} \\
JoyAI-VL-Interaction & \href{https://arxiv.org/html/2610.36959v1\#S5.T1}{\textcolor{black}{61.02}} & \href{https://arxiv.org/html/2610.36959v1\#S5.T1}{\textcolor{black}{52.29}} & \href{https://arxiv.org/html/2610.36959v1\#S5.T1}{\textcolor{black}{47.50}} & \href{https://arxiv.org/html/2610.36959v1\#S5.T1}{\textcolor{black}{18.91}} & \href{https://arxiv.org/html/2610.36959v1\#S5.T1}{\textcolor{black}{30.43}} & 29.00 & 17.50 & 26.95 \\
LiveStar-8B          & 32.38 & 11.93 & 12.50 & 18.07 & 6.52  & 33.50 & 8.50  & 13.99 \\
MMDuet2              & \href{https://arxiv.org/html/2612.17232v2\#S18.T17}{\textcolor{black}{47.50}} & \href{https://arxiv.org/html/2612.17232v2\#S18.T17}{\textcolor{black}{40.80}} & \href{https://arxiv.org/html/2612.17232v2\#S18.T17}{\textcolor{black}{45.00}} & \href{https://arxiv.org/html/2612.17232v2\#S18.T17}{\textcolor{black}{33.20}} & \href{https://arxiv.org/html/2612.17232v2\#S18.T17}{\textcolor{black}{20.70}} & 46.00 & \textbf{97.00} & 16.56 \\
\midrule
\multicolumn{9}{l}{\textit{Timing controllers (4B)}} \\
Qwen3.5-4B           & 66.42 & 57.80 & 51.25 & 31.93 & 18.48 & 55.00 & 13.00 & 37.45 \\
Binary Jev           & 56.09 & 46.79 & 47.50 & 48.74 & 22.83 & 37.50 & 64.50 & 34.67 \\
\rowcolor{PtwoCSFTGray}
P2C-SFT-Zero-4B       & 69.86 & 73.39 & 56.25 & 65.97 & 38.04 & 43.00 & 73.50 & 41.05 \\
\hspace*{2em}+Vanilla SFT & 71.19 & 74.77 & 57.50 & 69.75 & 47.83 & 49.00 & 92.50 & 43.52 \\
\rowcolor{PtwoCOPSDSoftBlue}
\hspace*{2em}\textbf{+P2C-OPSD} & \textbf{74.11} & \textbf{75.69} & 63.75 & \textbf{70.17} & \textbf{54.35} & \textbf{57.00} & \textbf{97.00} & \textbf{44.34} \\
\bottomrule
\end{tabularx}
\endgroup
\caption{Response timing (\%). The two continuations share an initial checkpoint. Omni-MMI PT scores silence on noise queries. IPI-PT scores the first response under continuous polling. Bold marks column maxima, including ties.}
\label{tab:main}
\end{table*}

\begin{table}[t]
\centering
\begingroup
\footnotesize
\setlength{\tabcolsep}{2pt}
\renewcommand{\arraystretch}{1.12}
\definecolor{PtwoCSFTGray}{HTML}{F0F0F0}
\definecolor{PtwoCOPSDSoftBlue}{HTML}{E8F1FA}
\begin{tabularx}{\columnwidth}{l*{2}{>{\centering\arraybackslash}X}}
\toprule
& LivePro & Proactive \\
\cmidrule(lr){2-2}\cmidrule(lr){3-3}
System & DC$\uparrow$ & PAUC$\uparrow$ \\
\midrule
JoyAI-VL-Interaction & 7.46 & 43.53 \\
LiveStar-8B          & 5.97 & 52.31 \\
MMDuet2              & --   & 42.14 \\
\midrule
Qwen3.5-4B           & 8.96 & 44.48 \\
Binary Jev           & 7.46 & 45.37 \\

P2C-SFT-Zero-4B       & 7.46 & 46.64 \\
\hspace*{2em}+Vanilla SFT & 8.96 & 52.92 \\

\hspace*{2em}\textbf{+P2C-OPSD} & \textbf{10.45} & \textbf{54.92} \\
\bottomrule
\end{tabularx}
\endgroup
\caption{End-to-end scores with a frozen Qwen3.8-VL-27B Worker (\%). DC measures final-count accuracy. PAUC averages 3,510 ProactiveVideoQA reference turns at $\omega=0.5$. A dash denotes an unreported score.}
\label{tab:end-to-end}
\end{table}

\begin{table*}[t]
\centering
\begingroup
\small
\setlength{\tabcolsep}{3.8pt}
\renewcommand{\arraystretch}{1.08}
\definecolor{PtwoCFull}{HTML}{E8F1FA}
\begin{tabularx}{\textwidth}{lll*{7}{>{\raggedleft\arraybackslash}X}r}
\toprule
\multicolumn{3}{c}{Training configuration} &
\multicolumn{5}{c}{LiveProBench} &
\multicolumn{2}{c}{Omni-MMI} &
IPI Bench \\
\cmidrule(lr){1-3}\cmidrule(lr){4-8}\cmidrule(lr){9-10}\cmidrule(l){11-11}
Loss & Selection & Teacher hint & ES$\uparrow$ & OR$\uparrow$ & WR$\uparrow$ & AA$\uparrow$ & SS$\uparrow$ & PA$\uparrow$ & PT$\uparrow$ & PT$\uparrow$ \\
\midrule
\rowcolor{PtwoCFull}
Reverse KL & DAS & Evidence + action & 74.11 & \textbf{75.69} & \textbf{63.75} & 70.17 & \textbf{54.35} & \textbf{57.00} & \textbf{97.00} & 44.34 \\
\emph{Forward KL} & DAS & Evidence + action & \textbf{74.61} & 74.77 & 58.75 & 72.69 & 45.65 & 49.00 & 73.50 & 44.03 \\
\emph{JSD} & DAS & Evidence + action & 74.07 & 71.56 & 52.50 & \textbf{73.53} & 35.87 & 39.00 & 65.00 & 40.33 \\
\addlinespace[2.5pt]
Reverse KL & \emph{Uniform} & Evidence + action & 71.81 & 74.31 & 60.00 & 71.85 & 47.83 & 51.50 & 68.50 & \textbf{44.55} \\
Reverse KL & DAS & \emph{Action only} & 73.67 & 72.94 & 60.00 & 72.27 & 48.91 & 54.50 & 73.00 & 44.44 \\
\addlinespace[2.5pt]
\emph{Hard-label CE} & DAS & -- & 74.30 & 74.31 & 58.75 & 72.69 & 46.74 & 51.00 & 73.50 & 44.14 \\
\bottomrule
\end{tabularx}
\endgroup
\caption{Training ablations after 200 updates (\%). All variants recompute targets on their own histories and use native replay. Italics mark changes from full P2C-OPSD (shaded). Hard-label CE uses no teacher.}
\label{tab:opsd-ablations}
\par\medskip
\begingroup
\captionsetup{type=figure}
\centering
\includegraphics[width=\textwidth,trim={0bp 24bp 0bp 12bp},clip]{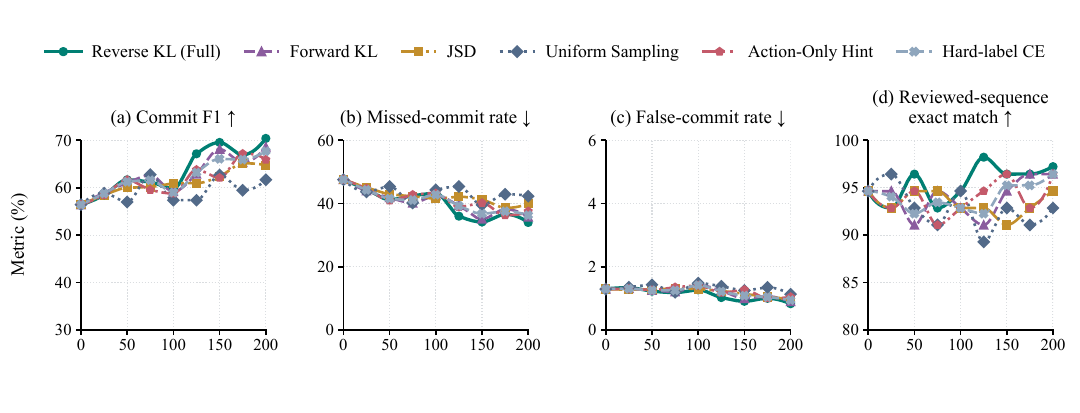}
\caption{Validation for the six training variants in Table~\ref{tab:opsd-ablations}. Panels (a--c) score \commit{} versus silence. Panel (d) averages sequence exact match over runs. Markers indicate evaluated checkpoints.}
\label{fig:opsd-dynamics}
\endgroup

\end{table*}

\subsection{Experimental setup}
\label{sec:data}
\paragraph{Training data.}
The OV21 training split contains 85,362 binary decisions from 1,689 streams. Only 4,634 call for a response. To distinguish silent actions, we review 805 decisions across 560 requests on Something-Something V2 training videos \citep{something}. We use 728 decisions for initial SFT and hold out 77 for validation. For post-training, we revisit 162 training videos at difficult boundaries such as withdrawal and repeated events. This yields 1,483 reviewed decisions across 228 requests. Model-assisted review uses the request and video prefix, with the proposed label hidden. Withdrawals receive an extra check (Appendix~\ref{app:data}).

\paragraph{Matched continuations.}
We use held-out source data to select P2C-SFT-Zero-4B at update 256. We continue training this four-state controller for 200 updates under each protocol. Vanilla SFT uses reference histories. P2C-OPSD uses targets recomputed on student histories to select decisions and guide the teacher. We match the reviewed pool, native replay batches, optimizer settings, and number of examples contributing gradients. OPSD also requires rollouts and teacher scoring (Appendix~\ref{app:training}).

\paragraph{Timing protocols.}
On Omni-MMI Proactive Alerting (PA) and IPI Proactive Timing (IPI-PT), we poll once per second using the controller's own history and score its first \commit{}. PA accepts alerts within the annotated interval for each of 200 requests \citep{omnimmi}. IPI-PT allows $\pm1$\,s around the trigger and weights all 972 requests equally \citep{ipi}. Omni-MMI Proactive Turn-taking (PT) tests silence on 200 noise queries, with one decision per text-video dialogue.

LiveProBench replays the reference dialogue for 844 timing examples \citep{live}. Event Sensitivity (ES) is the geometric mean of the scores for responding and for staying silent beforehand. We report accuracy for Onset Response (OR), Window Response (WR), Anomaly Alert (AA), and Sustained Silence (SS). Duplicate Counting (DC) uses actual replies and scores the final count.

\paragraph{Systems and inputs.}
The two 4B baselines are prompted Qwen3.5-4B and ProAgent's Binary Jev \citep{yang2026proactive}. We also evaluate larger vision-language models and streaming assistants with their native visual processors. Standalone models generate their own replies. For DC and ProactiveVideoQA \citep{yang2026proactive}, all systems in Table~\ref{tab:end-to-end} use the same frozen Worker to generate answers. Tables~\ref{tab:main}--\ref{tab:opsd-ablations} use full windows and on-demand answers. Appendix~\ref{app:protocol-matrix} details the model adapters and input budgets.

\subsection{Response timing and answer quality}
\label{sec:results}
On Omni-MMI PA, P2C-OPSD issues one fewer alert than Vanilla SFT (195 vs.\ 196), yet 16 more arrive on time (114 vs.\ 98). All 18 newly correct alerts were early under Vanilla SFT (see examples in Figure~\ref{fig:real-pa-cases}). Of the 98 previously timely alerts, 96 remain timely, one arrives late, and one is missed.

\paragraph{Would a fixed delay suffice?}
We shift all Vanilla SFT alerts by a common delay, leaving silent requests unchanged. The best delay on the test set (7\,s) brings 13 early alerts into the window but pushes six past it. This gives 105 timely alerts (52.5\%) versus 114 (57\%) for P2C-OPSD.

On continuous IPI-PT, P2C-OPSD corrects 35 errors, including 25 early alerts. However, 27 previously timely responses miss the window, leaving a net gain of eight out of 972. At update 200, the paired 95\% bootstrap interval for the 8.00-point PA gain is $[3.98,12.50]$. The interval for the 0.82-point IPI gain spans zero ($[-0.74,2.38]$, Appendix~\ref{app:protocol-matrix}). Separate 100-update runs also favor OPSD on both tasks (Table~\ref{tab:additional-results}(a)).

\paragraph{Across benchmarks.}
P2C-OPSD improves on Vanilla SFT across all eight timing metrics, gaining 2.92 points on LiveProBench ES (Table~\ref{tab:main}). It ties MMDuet2 on noise rejection (97\%) and scores 11 points higher on PA.

Timing changes which frames the Worker sees. With the Worker fixed, P2C-OPSD raises ProactiveVideoQA PAUC from 52.92 to 54.92 (Table~\ref{tab:end-to-end}). Counting remains difficult.

\subsection{Learning to act while silent}
\label{sec:analysis}
\begin{figure*}[t]
\centering
\includegraphics[width=\textwidth,trim={5.94909bp 82.88853bp 1.76000bp 47.29564bp},clip]{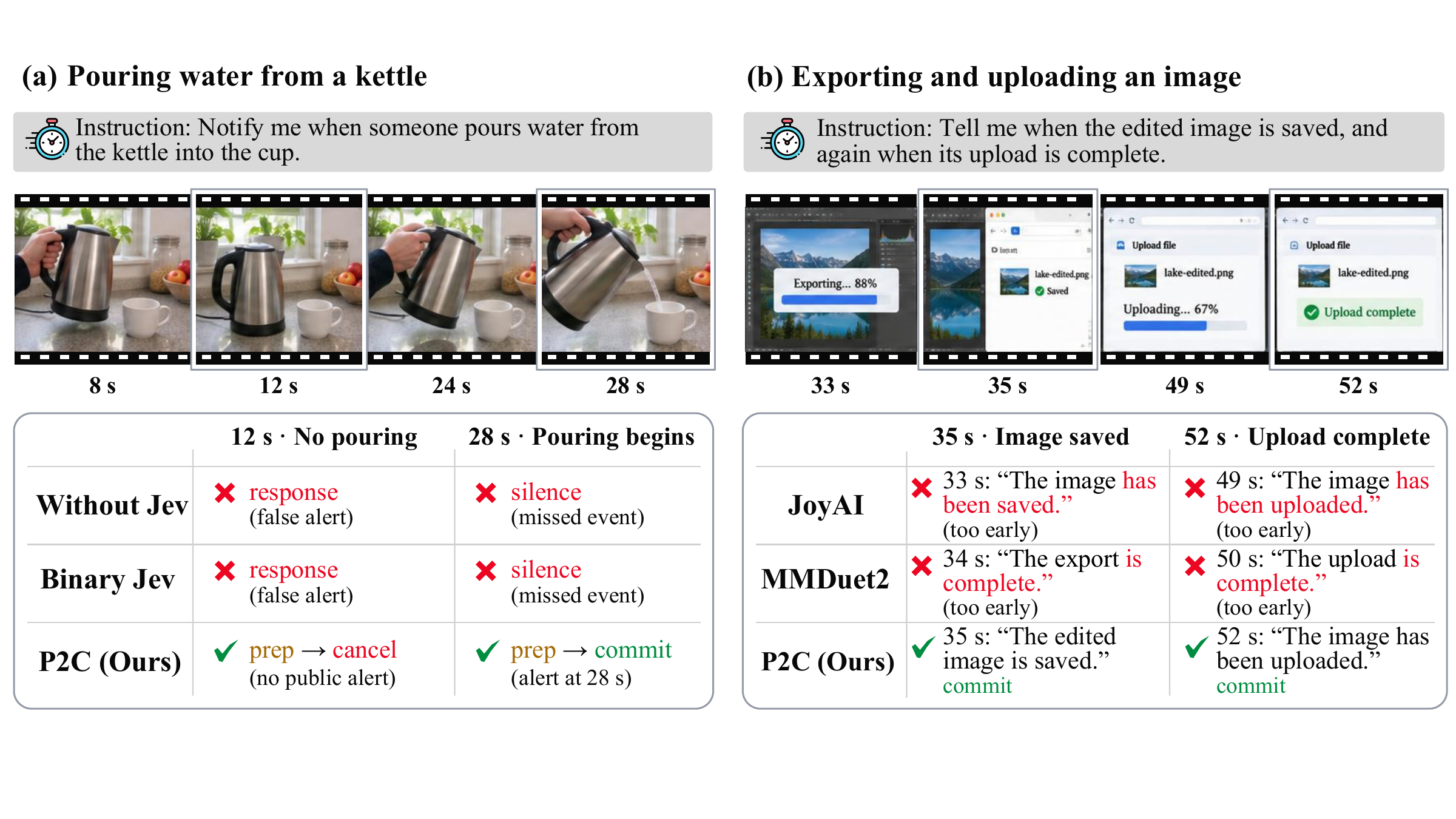}
\caption{Response timing for two standing requests. (a) The kettle is lifted twice, but water flows only on the second attempt. (b) Saving the image and completing the upload each warrant an alert.}
\label{fig:cases}
\end{figure*}

\paragraph{Distillation beyond hard labels.}
Hard-label CE and P2C-OPSD both recompute $a_t^*$ on student histories and use DAS. Distilling the teacher's action distribution improves six of eight metrics over fitting $a_t^*$ directly (Table~\ref{tab:opsd-ablations}). Hard-label CE scores higher on ES and AA.

On Omni-MMI, PA rises from 51\% with hard-label CE to 54.5\% with an action-only hint and 57\% with the full hint. Noise rejection stays near 73\% for the first two variants but reaches 97\% when the hint includes evidence.

\paragraph{Choice of divergence.}
With DAS and the hint fixed, reverse KL outperforms forward KL and JSD on six of eight metrics. It exceeds forward KL by 8 points on PA and 23.5 on noise rejection. Forward KL leads on ES and JSD on AA.

\paragraph{Decision-aware selection.}
The binary metrics in Figure~\ref{fig:opsd-dynamics}(a--c) treat \idle{} and \cancel{} alike. DAS counts a missed cancellation as an error. At update 200, mean sequence exact match in panel~(d) reaches 97.21\% with DAS and 92.86\% with uniform sampling. Uniform sampling leads by 0.21 points on IPI-PT.

\subsection{Inference efficiency}
We measure how long the controller takes to choose an action and how long the user waits after \commit{} for the first answer token. We fix the P2C-OPSD checkpoint and average percentiles over three paired runs on two H100s (Appendix~\ref{app:efficiency-protocol}).
\begin{table}[t]
\centering
\caption{\textbf{Controller latency} in ms excluding preprocessing. Agreement with the full window (\%) fixes prior actions and pending state. $\Delta$ES (points) uses each policy's own outputs.}
\label{tab:inference-efficiency}
\begingroup
\footnotesize
\setlength{\tabcolsep}{2pt}
\renewcommand{\arraystretch}{1.14}
\begin{tabularx}{\columnwidth}{@{}l*{4}{>{\raggedleft\arraybackslash}X}@{}}
\toprule
Configuration & P50$\downarrow$ & P95$\downarrow$ & Agree.$\uparrow$ & $\Delta$ES$\uparrow$ \\
\midrule
Full-window ref. & 131.92 & 363.01 & 100.00 & 0.00 \\
\hspace{0.35em}+ SGTC & 91.27 & 132.21 & 96.85 & $+0.27$ \\
\hspace{0.35em}\textbf{+ SGTC + SPAD} & 90.09 & 131.25 & 96.85 & $+0.27$ \\
\midrule
Uniform-$K$ + SPAD & 90.07 & 131.38 & 96.32 & $-0.27$ \\
\bottomrule
\end{tabularx}
\endgroup
\end{table}

\begin{table}[t]
\centering
\caption{\textbf{Answer generation.} Time from commitment to first token (s), GPU seconds per video minute, and peak memory per GPU (GB).}
\label{tab:answer-efficiency}
\begingroup
\footnotesize
\setlength{\tabcolsep}{2pt}
\renewcommand{\arraystretch}{1.14}
\begin{tabularx}{\columnwidth}{@{}l*{4}{>{\raggedleft\arraybackslash}X}@{}}
\toprule
Configuration & P50$\downarrow$ & P95$\downarrow$ & Cost$\downarrow$ & Mem.$\downarrow$ \\
\midrule
On-demand prefill & 47.57 & 201.26 & 14.95 & 56.41 \\
w/o budget & 45.46 & 196.45 & 17.23 & 59.35 \\
w/o cancellation & 46.87 & 198.26 & 15.79 & 58.93 \\
\textbf{Full BSP} & 46.23 & 197.96 & 15.05 & 56.58 \\
\bottomrule
\end{tabularx}
\endgroup
\end{table}

\paragraph{Controller latency.}
SGTC and SPAD cut median latency by 31.7\% and P95 by 63.8\% relative to the full window (Table~\ref{tab:inference-efficiency}). SGTC retains 33.08\% of visual tokens. SPAD saves another 1.18\,ms at the median with unchanged agreement and ES. With SPAD and eight frames, SGTC gains 0.54 ES points over uniform sampling at similar latency.

\paragraph{Cost of preparing early.}
We replay fixed actions and arrival times, counting queueing and discarded work (Table~\ref{tab:answer-efficiency}). Compared with on-demand prefill, BSP cuts the median wait by 1.34\,s (2.8\%) for 0.7\% more GPU work. Lifting the 1,024-token cap saves another 0.77\,s at 14.5\% higher cost. Cancellation saves time and GPU work.

\subsection{Case studies}
\label{sec:case-study}
In Figure~\ref{fig:cases}(a), the P2C Controller prepares each time the kettle is lifted. At 12\,s, it cancels preparation as the kettle is set down but keeps the request active. It commits when water flows at 28\,s. Binary Jev raises a false alert at 12\,s and misses the pour.

In Figure~\ref{fig:cases}(b), JoyAI and MMDuet2 report completion while each operation is still in progress. The controller triggers separate alerts when ``Saved'' appears at 35\,s and ``Upload complete'' at 52\,s. Appendix~\ref{app:case-comparisons} gives further examples.

\section{Conclusion}
A controller can remain silent at the right time yet fail to cancel a pending preparation. P2C makes such errors visible by supervising silent actions. We use visual annotations and the student's own history to recompute targets for on-policy self-distillation. Experiments demonstrate that P2C-OPSD outperforms continued SFT on all eight timing metrics across three benchmarks. On six metrics, distilling the teacher's action distribution outperforms fitting the recomputed targets directly. At inference, the preparation state guides frame selection and speculative prefill, while single-pass action decoding reduces latency. Our findings suggest that supervising what a controller does while silent helps it learn when to speak.

\label{main-end}
\clearpage
\section*{Limitations}
\paragraph{Evaluating silent actions.}
Our sequence metric evaluates actions at selected moments in staged videos. In less structured settings, several silent actions may be reasonable given the same evidence and action history. A brief pause, for example, may justify either retaining or canceling a pending preparation. Extending partial-label supervision to such ambiguous decisions could better accommodate uncertainty in streaming interactions.

\paragraph{Latency under load.}
The value of early preparation depends on when computational resources are available. Our fixed-trajectory replay isolates the trade-off between post-commit latency and GPU work. When multiple streams share a Worker, speculative computation for one request may delay another. Adapting the preparation budget to workload and resource availability is a promising direction for deployment.

\bibliography{references}

@misc{duet,
      title={{VideoLLM Knows When to Speak: Enhancing Time-Sensitive Video Comprehension with Video-Text Duet Interaction Format}}, 
      author={Yueqian Wang and Xiaojun Meng and Yuxuan Wang and Jianxin Liang and Jiansheng Wei and Huishuai Zhang and Dongyan Zhao},
      year={2024},
      eprint={2411.17991},
      archivePrefix={arXiv},
      primaryClass={cs.CV},
      url={https://arxiv.org/abs/2411.17991}, 
}

@misc{duet2,
      title={{MMDuet2: Enhancing Proactive Interaction of Video MLLMs with Multi-Turn Reinforcement Learning}}, 
      author={Yueqian Wang and Songxiang Liu and Disong Wang and Nuo Xu and Guanglu Wan and Huishuai Zhang and Dongyan Zhao},
      year={2025},
      eprint={2512.06810},
      archivePrefix={arXiv},
      primaryClass={cs.CV},
      url={https://arxiv.org/abs/2512.06810}, 
}

@inproceedings{gkd,
  url = {https://proceedings.iclr.cc/paper_files/paper/2024/file/5be69a584901a26c521c2b51e40a4c20-Paper-Conference.pdf},
  author = {Agarwal, Rishabh and Vieillard, Nino and Zhou, Yongchao and Stanczyk, Piotr and Ramos, Sabela and Geist, Matthieu and Bachem, Olivier},
  title = {{On-Policy Distillation of Language Models: Learning from Self-Generated Mistakes}},
  year = {2024},
  booktitle = {International Conference on Learning Representations},
}

@misc{ipi,
  doi = {10.48550/ARXIV.2605.27074},
  url = {https://arxiv.org/abs/2605.27074},
  author = {Li, Jinzhao and Chen, Yinuo and Song, Wenxuan and Lei, Yijia and Zhang, Yichi and Yan, Honglei and Pan, Panwang and Liu, Miao},
  title = {{IPIBench: Evaluating Interactive Proactive Intelligence of MLLMs under Continuous Streams}},
  year = {2026},
  howpublished = {arXiv preprint arXiv:2605.27074},
}

@misc{live,
      title={{LiveProBench}: Can Streaming Video Models Really Interact Like Humans?}, 
      author={Kaixuan Du and Xin Wan and Hang Zhang and Meng Cao and Dai Guan and Ming Chen and YuKun Wang},
      year={2026},
      eprint={2609.12658},
      archivePrefix={arXiv},
      primaryClass={cs.LG},
      url={https://arxiv.org/abs/2609.12658}, 
}

@misc{liveopsd,
  doi = {10.48550/ARXIV.2610.36959},
  url = {https://arxiv.org/abs/2610.36959},
  author = {Du, Kaixuan and Wan, Xin and Guan, Dai and Chen, Ming and Jiang, Xiaoxi and Jiang, Guanjun},
  title = {{Live-OPSD: On-Policy Self-Distillation for Proactive Streaming Large Video Models}},
  year = {2026},
  howpublished = {arXiv preprint arXiv:2610.36959},
}

@inproceedings{lora,
  url = {https://openreview.net/forum?id=nZeVKeeFYf9},
  author = {Hu, Edward J. and Shen, Yelong and Wallis, Phillip and Allen-Zhu, Zeyuan and Li, Yuanzhi and Wang, Shean and Wang, Lu and Chen, Weizhu},
  title = {{LoRA: Low-Rank Adaptation of Large Language Models}},
  year = {2022},
  booktitle = {International Conference on Learning Representations},
}

@InProceedings{omnimmi,
    author    = {Wang, Yuxuan and Wang, Yueqian and Chen, Bo and Wu, Tong and Zhao, Dongyan and Zheng, Zilong},
    title     = {{OmniMMI}: A Comprehensive Multi-modal Interaction Benchmark in Streaming Video Contexts},
    booktitle = {Proceedings of the IEEE/CVF Conference on Computer Vision and Pattern Recognition (CVPR)},
    month     = {June},
    year      = {2025},
    pages     = {18925--18935},
url = {https://openaccess.thecvf.com/content/CVPR2025/html/Wang_OmniMMI_A_Comprehensive_Multi-modal_Interaction_Benchmark_in_Streaming_Video_Contexts_CVPR_2025_paper.html}
}

@InProceedings{qian2025dispider,
    author    = {Qian, Rui and Ding, Shuangrui and Dong, Xiaoyi and Zhang, Pan and Zang, Yuhang and Cao, Yuhang and Lin, Dahua and Wang, Jiaqi},
    title     = {{Dispider}: Enabling Video {LLMs} with Active Real-Time Interaction via Disentangled Perception, Decision, and Reaction},
    booktitle = {Proceedings of the IEEE/CVF Conference on Computer Vision and Pattern Recognition (CVPR)},
    month     = {June},
    year      = {2025},
    pages     = {24045--24055}
 ,
 url = {https://openaccess.thecvf.com/content/CVPR2025/html/Qian_Dispider_Enabling_Video_LLMs_with_Active_Real-Time_Interaction_via_Disentangled_CVPR_2025_paper.html}
}

@inproceedings{ross2011dagger,
  url = {https://proceedings.mlr.press/v15/ross11a.html},
  author = {Ross, Stephane and Gordon, Geoffrey and Bagnell, Drew},
  title = {{A Reduction of Imitation Learning and Structured Prediction to No-Regret Online Learning}},
  year = {2011},
  booktitle = {Proceedings of the Fourteenth International Conference on Artificial Intelligence and Statistics},
  pages = {627--635},
  volume = {15},
  series = {Proceedings of Machine Learning Research},
}

@InProceedings{something,
author = {Goyal, Raghav and Ebrahimi Kahou, Samira and Michalski, Vincent and Materzynska, Joanna and Westphal, Susanne and Kim, Heuna and Haenel, Valentin and Fruend, Ingo and Yianilos, Peter and Mueller-Freitag, Moritz and Hoppe, Florian and Thurau, Christian and Bax, Ingo and Memisevic, Roland},
title = {{The "Something Something" Video Database for Learning and Evaluating Visual Common Sense}},
booktitle = {Proceedings of the IEEE International Conference on Computer Vision (ICCV)},
month = {Oct},
year = {2017},
url = {https://openaccess.thecvf.com/content_iccv_2017/html/Goyal_The_Something_Something_ICCV_2017_paper.html}
}

@inproceedings{wang2025streambridge, series={NeurIPS 2025}, title={{StreamBridge}: Turning Your Offline Video Large Language Model into a Proactive Streaming Assistant}, url={http://dx.doi.org/10.52202/085713-4406}, DOI={10.52202/085713-4406}, booktitle={Advances in Neural Information Processing Systems 38}, publisher={Neural Information Processing Systems Foundation, Inc. (NeurIPS)}, author={Wang, Haibo and Feng, Bo and Lai, Zhengfeng and Xu, Mingze and Li, Shiyu and Ge, Weifeng and Dehghan, Afshin and Cao, Meng and Huang, Ping}, year={2025}, pages={146647--146674}, collection={NeurIPS 2025} }

@misc{yang2026proactive,
  doi = {10.48550/ARXIV.2610.16967},
  url = {https://arxiv.org/abs/2610.16967},
  author = {Yang, Zhenhua and Liang, Jiafeng and Zhou, Xingyu and Jiang, Yi and Cao, Xiayu and Chen, Zui and Wang, Luqi and Sun, Haiyang and Xiang, Yufei and Li, Chang and Mu, Rongchuan and Chi, Bowen and Tong, Zihe and Li, Mingyu and Ma, Huijie and Yang, Yiqiao and Ren, Baoqi and Ma, Zhiming and Zhu, Zhihao and Ji, Jiahao and Wang, Zhuoyao and Wang, Qianyu and Liu, Xiangyu and Wang, Zixiang and Zhang, Shunliang and Liu, Ming and Feng, Xiaocheng and Tang, Duyu and Qin, Bing},
  title = {Proactive Physical {AI} through Continuous Observation and Timely Intervention},
  howpublished = {arXiv preprint arXiv:2610.16967},
  year = {2026},
}

@misc{evibridge,
  doi = {10.48550/ARXIV.2611.20916},
  url = {https://arxiv.org/abs/2611.20916},
  author = {Huang, Zhichao and Cai, Changheng and Ren, Song and Zhao, Zhichen and Liu, Hongsen and Zheng, Chaoyang and Wu, Wenxi and Long, Yichen and Fang, Yuan and Wang, Luya and Liu, Gufeng and Wang, Yuchen},
  title = {{EviBridge}: Encoding Predictive Visual Evidence for Proactive Interaction},
  year = {2026},
}

@misc{qwen35,
  title = {{Qwen3.5}: Towards Native Multimodal Agents},
  author = {{Qwen Team}},
  month = feb,
  year = {2026},
  url = {https://qwen.ai/blog?id=qwen3.5},
}

@article{opd,
  title = {{On-Policy Distillation}},
  author = {Kevin Lu and {Thinking Machines Lab}},
  journal = {Thinking Machines Lab: Connectionism},
  year = {2025},
  doi = {10.64434/tml.20251026},
  url = {https://thinkingmachines.ai/blog/on-policy-distillation/},
}

@inproceedings{opsd,
  title = {{Self-Distilled Reasoner: On-Policy Self-Distillation for Large Language Models}},
  author = {Siyan Zhao and Zhihui Xie and Mengchen Liu and Jing Huang and Guan Pang and Feiyu Chen and Aditya Grover},
  year = {2026},
  booktitle = {Proceedings of the 43rd International Conference on Machine Learning},
  volume = {306},
  series = {Proceedings of Machine Learning Research},
  pages = {162433--162448},
  publisher = {PMLR},
  url = {https://proceedings.mlr.press/v306/zhao26be.html},
}

@inproceedings{sdpo,
  title = {{Reinforcement Learning via Self-Distillation}},
  author = {Jonas H{\"u}botter and Frederike L{\"u}beck and Lejs Deen Behric and Anton Baumann and Marco Bagatella and Daniel Marta and Ido Hakimi and Idan Shenfeld and Thomas Kleine Buening and Carlos Guestrin and Andreas Krause},
  year = {2026},
  booktitle = {Proceedings of the 43rd International Conference on Machine Learning},
  volume = {306},
  series = {Proceedings of Machine Learning Research},
  pages = {48677--48721},
  publisher = {PMLR},
  url = {https://proceedings.mlr.press/v306/hubotter26a.html},
}

@inproceedings{livestar,
  title = {{LiveStar: Live Streaming Assistant for Real-World Online Video Understanding}},
  author = {Zhenyu Yang and Kairui Zhang and Yuhang Hu and Bing Wang and Shengsheng Qian and Bin Wen and Fan Yang and Tingting Gao and Weiming Dong and Changsheng Xu},
  year = {2025},
  booktitle = {Advances in Neural Information Processing Systems},
  volume = {38},
  pages = {31266--31304},
  doi = {10.52202/085713-1050},
  url = {https://proceedings.neurips.cc/paper_files/paper/2025/hash/2ce4f0b8e24c45318352068603153590-Abstract-Conference.html},
}

@inproceedings{livecc,
  title = {{LiveCC: Learning Video LLM with Streaming Speech Transcription at Scale}},
  author = {Joya Chen and Ziyun Zeng and Yiqi Lin and Wei Li and Zejun Ma and Mike Zheng Shou},
  year = {2025},
  booktitle = {Proceedings of the IEEE/CVF Conference on Computer Vision and Pattern Recognition},
  url = {https://showlab.github.io/livecc/},
}

@inproceedings{streamingvlm,
  title = {{StreamingVLM: Real-Time Understanding for Infinite Video Streams}},
  author = {Ruyi Xu and Guangxuan Xiao and Yukang Chen and Liuning He and Kelly Peng and Yao Lu and Song Han},
  year = {2026},
  booktitle = {International Conference on Learning Representations},
  url = {https://openreview.net/pdf/9fc4fe0ddb6a5275318a7e2fdfff43f16fddb7a1.pdf},
}

@inproceedings{timechatonline,
  title = {{TimeChat-Online: 80\% Visual Tokens are Naturally Redundant in Streaming Videos}},
  author = {Linli Yao and Yicheng Li and Yuancheng Wei and Lei Li and Shuhuai Ren and Yuanxin Liu and Kun Ouyang and Lean Wang and Shicheng Li and Sida Li and Lingpeng Kong and Qi Liu and Yuanxing Zhang and Xu Sun},
  year = {2025},
  booktitle = {Proceedings of the 33rd ACM International Conference on Multimedia},
  url = {https://doi.org/10.1145/3746027.3754839},
  doi = {10.1145/3746027.3754839},
  pages = {10807--10816},
  publisher = {ACM},
}

@inproceedings{rekv,
  title = {{Streaming Video Question-Answering with In-context Video KV-Cache Retrieval}},
  author = {Shangzhe Di and Zhelun Yu and Guanghao Zhang and Haoyuan Li and Tao Zhong and Hao Cheng and Bolin Li and Wanggui He and Fangxun Shu and Hao Jiang},
  year = {2025},
  booktitle = {International Conference on Learning Representations},
  url = {https://arxiv.org/abs/2503.00540},
}

@inproceedings{dycoke,
  title = {{DyCoke: Dynamic Compression of Tokens for Fast Video Large Language Models}},
  author = {Keda Tao and Can Qin and Haoxuan You and Yang Sui and Huan Wang},
  year = {2025},
  booktitle = {Proceedings of the IEEE/CVF Conference on Computer Vision and Pattern Recognition},
  url = {https://arxiv.org/abs/2411.15024},
}

@misc{mirage2026,
  title = {{MIRAGE}: Unlocking Proactive Video Understanding from Image Streams},
  author = {Moritz B{\"o}hle and Hedi {Ben Younes} and Hala Chafik and Am{\'e}lie Royer},
  year = {2026},
  howpublished = {arXiv preprint arXiv:2612.11602},
  doi = {10.48550/arXiv.2612.11602},
  url = {https://arxiv.org/abs/2612.11602}
}

@misc{efficientstream2026,
  title = {{EfficientStream}: Towards Real-Time Streaming Video Understanding on Mobile Devices},
  author = {Ahmed Heakl and Abdelrahman Elsayed and Rana Zayed and Abdelrahman M. Shaker and Fahad Shahbaz Khan and Salman Khan},
  year = {2026},
  howpublished = {arXiv preprint arXiv:2612.17232},
  doi = {10.48550/arXiv.2612.17232},
  url = {https://arxiv.org/abs/2612.17232}
}

@misc{omnistreamingeval2026,
  title = {{Omni-StreamingEval}: Evaluating Real-Time Streaming Omni-Modal Interaction},
  author = {Chaoqun He and Mingyang Xiang and Yingjing Xu and Bokai Xu and Junbo Cui and Jie Zhou and Yuan Yao and Lijie Wen},
  year = {2026},
  howpublished = {arXiv preprint arXiv:2605.17360},
  doi = {10.48550/arXiv.2605.17360},
  url = {https://arxiv.org/abs/2605.17360v3}
}

@misc{streamdr2026,
  title = {{StreamDR}: Benchmarking Deep Research on Streaming Video},
  author = {Duowen Chen and Xudong Xie and {Teng Yihua} and Jihao Wu and Minghui Liao and Dandan Tu and Yan Wang},
  year = {2026},
  howpublished = {arXiv preprint arXiv:2611.41405},
  doi = {10.48550/arXiv.2611.41405},
  url = {https://arxiv.org/abs/2611.41405}
}

@misc{uopsd2026,
  title = {On-Policy Self-Distillation without Any Supervision},
  author = {Yijiang Li and Bingyang Wang and Yijun Liang and Yunjie Tian and Di Fu and Nuno Vasconcelos},
  year = {2026},
  howpublished = {arXiv preprint arXiv:2608.06296},
  doi = {10.48550/arXiv.2608.06296},
  url = {https://arxiv.org/abs/2608.06296v2}
}

@misc{bopsd2026,
  title = {Train Ahead, Distill Back: Bootstrapping On-Policy Self-Distillation for Large Language Models},
  author = {Zheng Zhang and Xinyue Tan and Lufei Li and Xinyi Zhang and Yexin Li and Kan Ren},
  year = {2026},
  howpublished = {arXiv preprint arXiv:2609.37132},
  doi = {10.48550/arXiv.2609.37132},
  url = {https://arxiv.org/abs/2609.37132}
}

@misc{bachkaniwala2026stream2llm,
  title = {{Stream2LLM}: Overlap Context Streaming and Prefill for Reduced Time-to-First-Token ({TTFT})},
  author = {Rajveer Bachkaniwala and Chengqi Luo and Richard So and Divya Mahajan and Kexin Rong},
  year = {2026},
  howpublished = {arXiv preprint arXiv:2604.16395},
  doi = {10.48550/arXiv.2604.16395},
  url = {https://arxiv.org/abs/2604.16395}
}

@misc{qwen3omni2025,
  title = {{Qwen3-Omni} Technical Report},
  author = {Jin Xu and Zhifang Guo and Hangrui Hu and Yunfei Chu and Xiong Wang and Jinzheng He and Yuxuan Wang and Xian Shi and Ting He and Xinfa Zhu and Yuanjun Lv and Yongqi Wang and Dake Guo and He Wang and Linhan Ma and Pei Zhang and Xinyu Zhang and Hongkun Hao and Zishan Guo and Baosong Yang and Bin Zhang and Ziyang Ma and Xipin Wei and Shuai Bai and Keqin Chen and Xuejing Liu and Peng Wang and Mingkun Yang and Dayiheng Liu and Xingzhang Ren and Bo Zheng and Rui Men and Fan Zhou and Bowen Yu and Jianxin Yang and Le Yu and Jingren Zhou and Junyang Lin},
  year = {2025},
  howpublished = {arXiv preprint arXiv:2509.17765},
  url = {https://arxiv.org/abs/2509.17765}
}

@misc{minicpmo2026,
  title = {{MiniCPM-o 4.5}: Towards Real-Time Full-Duplex Omni-Modal Interaction},
  author = {Junbo Cui and Bokai Xu and Chongyi Wang and Tianyu Yu and Weiyue Sun and Yingjing Xu and Tianran Wang and Zhihui He and Wenshuo Ma and Tianchi Cai and Jiancheng Gui and Luoyuan Zhang and Xian Sun and Fuwei Huang and Moye Chen and Zhuo Lin and Hanyu Liu and Qingxin Gui and Qingzhe Han and Yuyang Wen and Huiping Liu and Rongkang Wang and Yaqi Zhang and Hongliang Wei and Chi Chen and You Li and Kechen Fang and Jie Zhou and Yuxuan Li and Guoyang Zeng and Chaojun Xiao and Yankai Lin and Xu Han and Maosong Sun and Zhiyuan Liu and Yuan Yao},
  year = {2026},
  howpublished = {arXiv preprint arXiv:2604.27393},
  url = {https://arxiv.org/abs/2604.27393}
}
\clearpage
\appendix
\clearpage
\onecolumn
\section{Additional Evaluation Results}
\label{app:additional-evaluation}

We vary the training schedule and the Worker separately. Table~\ref{tab:additional-results}(a) asks whether the timing gains in Section~\ref{sec:results} also appear after a shorter continuation. Panel~(b) holds the 200-update controllers fixed and pairs each with a smaller Worker.

\begin{table*}[!ht]
\centering
\begingroup
\small
\setlength{\tabcolsep}{4pt}
\renewcommand{\arraystretch}{1.12}
\definecolor{PtwoCSFTGray}{HTML}{F0F0F0}
\definecolor{PtwoCOPSDSoftBlue}{HTML}{E8F1FA}
\begin{tabularx}{\textwidth}{l*{7}{>{\centering\arraybackslash}X}}
\toprule
\multicolumn{8}{l}{\textbf{(a) 100-update post-training}} \\
& \multicolumn{5}{c}{LiveProBench (27B Worker)} & Omni-MMI & IPI Bench \\
\cmidrule(lr){2-6}\cmidrule(lr){7-7}\cmidrule(l){8-8}
Controller & ES$\uparrow$ & OR$\uparrow$ & WR$\uparrow$ & AA$\uparrow$ & SS$\uparrow$ & PA$\uparrow$ & PT$\uparrow$ \\
\midrule
\hspace*{2em}+Vanilla SFT & 71.36 & 73.85 & 58.75 & \textbf{71.43} & 41.30 & 46.00 & 43.62 \\
\rowcolor{PtwoCOPSDSoftBlue}
\hspace*{2em}\textbf{+P2C-OPSD} & \textbf{72.96} & \textbf{77.52} & \textbf{63.75} & 71.01 & \textbf{47.83} & \textbf{55.50} & \textbf{45.78} \\
\bottomrule
\end{tabularx}
\par\medskip
\begin{tabularx}{\textwidth}{l*{6}{>{\centering\arraybackslash}X}}
\toprule
\multicolumn{7}{l}{\textbf{(b) LiveProBench with a shared 9B Worker}} \\
& \multicolumn{5}{c}{Timing} & Counting \\
\cmidrule(lr){2-6}\cmidrule(l){7-7}
Controller & ES$\uparrow$ & OR$\uparrow$ & WR$\uparrow$ & AA$\uparrow$ & SS$\uparrow$ & DC$\uparrow$ \\
\midrule
Qwen3.5-4B & 66.42 & 57.80 & 51.25 & 31.93 & 18.48 & 17.91 \\
Binary Jev & 56.09 & 46.79 & 47.50 & 48.74 & 22.83 & \textbf{20.90} \\
\midrule
\rowcolor{PtwoCSFTGray}
P2C-SFT-Zero-4B & 69.86 & 73.39 & 56.25 & 65.97 & 38.04 & 14.93 \\
\hspace*{2em}+Vanilla SFT & 71.19 & 74.77 & 57.50 & 69.75 & 47.83 & 16.42 \\
\rowcolor{PtwoCOPSDSoftBlue}
\hspace*{2em}\textbf{+P2C-OPSD} & \textbf{74.11} & \textbf{75.69} & \textbf{63.75} & \textbf{70.17} & \textbf{52.17} & 17.91 \\
\bottomrule
\end{tabularx}
\endgroup
\caption{Additional evaluation results (\%; higher is better). (a) Both methods independently start from P2C-SFT-Zero-4B and train for 100 updates; LiveProBench uses the frozen Qwen3.8-VL-27B Worker, while PA and continuous IPI evaluate controller timing. (b) All controllers share a frozen Qwen3.5-9B Worker; the two post-trained models use their fixed 200-update checkpoints without retraining. Bold marks the best score within each panel.}
\label{tab:additional-results}
\end{table*}

\paragraph{Timing after 100 updates.}
Both continuations start from P2C-SFT-Zero-4B and use the same 1,483 reviewed decisions and native replay pool as the main comparison. Each follows a cosine schedule that ends at update~100. The 100-update scores therefore come from separate training runs. Figure~\ref{fig:opsd-dynamics} instead follows checkpoints along the 200-update schedule.

On Omni-MMI PA, P2C-OPSD responds on time to 111 of 200 requests, compared with 92 for Vanilla SFT, a gain of 9.50 points. On continuous IPI-PT, the corresponding counts are 445 and 424 out of 972, a gain of 2.16 points. At 200 updates, the gains are 8.00 and 0.82 points (Table~\ref{tab:main}). On LiveProBench, P2C-OPSD improves four of the five timing scores at 100 updates. Vanilla SFT leads by 0.42 points on Anomaly Alert. Appendix~\ref{app:outcome-transitions} traces the changes in first responses from the common initial controller.

\paragraph{Timing and counting with a 9B Worker.}
With the frozen Qwen3.5-9B Worker, P2C-OPSD leads all five LiveProBench timing columns. Its largest gain over Vanilla SFT is 6.25 points on Window Response. For P2C-OPSD, the first four timing scores match Table~\ref{tab:main}, while Sustained Silence is 52.17\% here and 54.35\% in the main comparison.

Timing and counting give different rankings. The five timing tasks replay the reference dialogue, so generated replies do not enter later decisions. Duplicate Counting uses the Worker's actual replies. Accuracy rises from 16.42\% with Vanilla SFT to 17.91\% with P2C-OPSD, while Binary Jev leads at 20.90\%.

\clearpage
\twocolumn

\section{Data and Action Supervision}
\label{app:data}
\subsection{Native timing data}
\label{app:inventory}
A stream can contain many decisions about a single request. For OV21, our collection of native timing data, we retain streams with one standing request and an unambiguous link between the request and each response. We use only observations available after the request arrives. The training split contains 1,232 streams from refined-JoyAI, 263 from streaming-180s, 149 from refined-Glint, and 45 from TimeLens. The corresponding validation counts are 94, 60, 54, and 76 (Table~\ref{tab:data-inventory}).

A positive label specifies \commit{}. A silence label constrains the total probability of the legal silent actions (Equation~\ref{eq:partial-label}). It leaves open whether the controller should wait, prepare, or cancel. We use a four-second interval before a response to sample nearby decisions. This sampling rule supplies neither \prep{} labels nor reference actions.

\begin{table*}[t]
\centering\small
\setlength{\tabcolsep}{3pt}
\begin{minipage}[t]{0.56\textwidth}\centering
\textbf{Native binary supervision}\par\smallskip
\begin{tabular}{lrrrr}
\toprule
Split & Streams & Decisions & Commit & Noncommit\\
\midrule
Train & 1,689 & 85,362 & 4,634 & 80,728 \\
Validation & 284 & 17,497 & 650 & 16,847 \\
\bottomrule

\end{tabular}
\end{minipage}\hfill
\begin{minipage}[t]{0.40\textwidth}\centering
\textbf{Expanded reviewed training pool}\par\smallskip
\begin{tabular}{lrr}
\toprule
Action & Decisions & Share (\%)\\
\midrule
\idle{} & 924 & 62.31 \\
\prep{} & 440 & 29.67 \\
\commit{} & 65 & 4.38 \\
\cancel{} & 54 & 3.64 \\
\bottomrule

\end{tabular}
\end{minipage}
\caption{Supervision by source. OV21 labels (left) specify whether to respond. The expanded pool (right) contains 1,483 reviewed decisions across 228 requests in 162 videos. Counts use reference histories. Targets can change during OPSD as the student generates its own history. The 77 reviewed validation decisions across 56 sequences are separate from this pool.}
\label{tab:data-inventory}
\end{table*}

\subsection{Reviewed four-state supervision}
We use training videos from Something-Something V2 \citep{something} to construct 560 request sequences. They include 82 withdrawals, 81 completions, and 397 controls in which the requested action remains inactive. We use 728 of the 805 reviewed decisions for initial SFT and hold out 77 decisions across 56 sequences for validation. Of the 82 withdrawal sequences, 77 enter training and five enter validation.

\paragraph{Expanding the training pool.}
For both continuations, we revisit difficult moments in the training videos. The expanded pool replaces the initial reviewed training set and leaves validation unchanged. It includes 36 videos with withdrawals, 61 with examples of premature commitment, 46 with repeated events, and 17 contrasting closely related actions. These categories overlap. Different requests can refer to the same frame yet warrant different actions. The 1,483 decisions in Table~\ref{tab:data-inventory} therefore correspond to 1,106 distinct pairs of video and timestamp.

\paragraph{Model-assisted review.}
We obtain proposals and reviews in separate calls to \texttt{gpt-6.1-terra}. The reviewer sees the request and video prefix. We withhold the proposed label and all future frames. We obtain an additional check from \texttt{gemini-3.5-flash} for all 82 accepted withdrawal sequences and 13 completion sequences. For the expansion, \texttt{gpt-5.6-luna} proposes visual evidence and we inspect event boundaries. We exclude ambiguous or inconsistent cases. These identifiers refer to gateway models whose underlying versions can change. These checks do not give an independent human estimate of annotation accuracy.

\paragraph{Source separation.}
We exclude validation examples from expansion and optimization. We check source identities where available and compare images for exact matches. Missing video identifiers limit our ability to rule out near duplicates or prior exposure during pretraining. Development on public benchmarks informed our choice of training procedure.

\begin{figure*}[t]
\centering
\includegraphics[width=\textwidth,trim={4.25000bp 47.18500bp 0.00000bp 40.68500bp},clip]{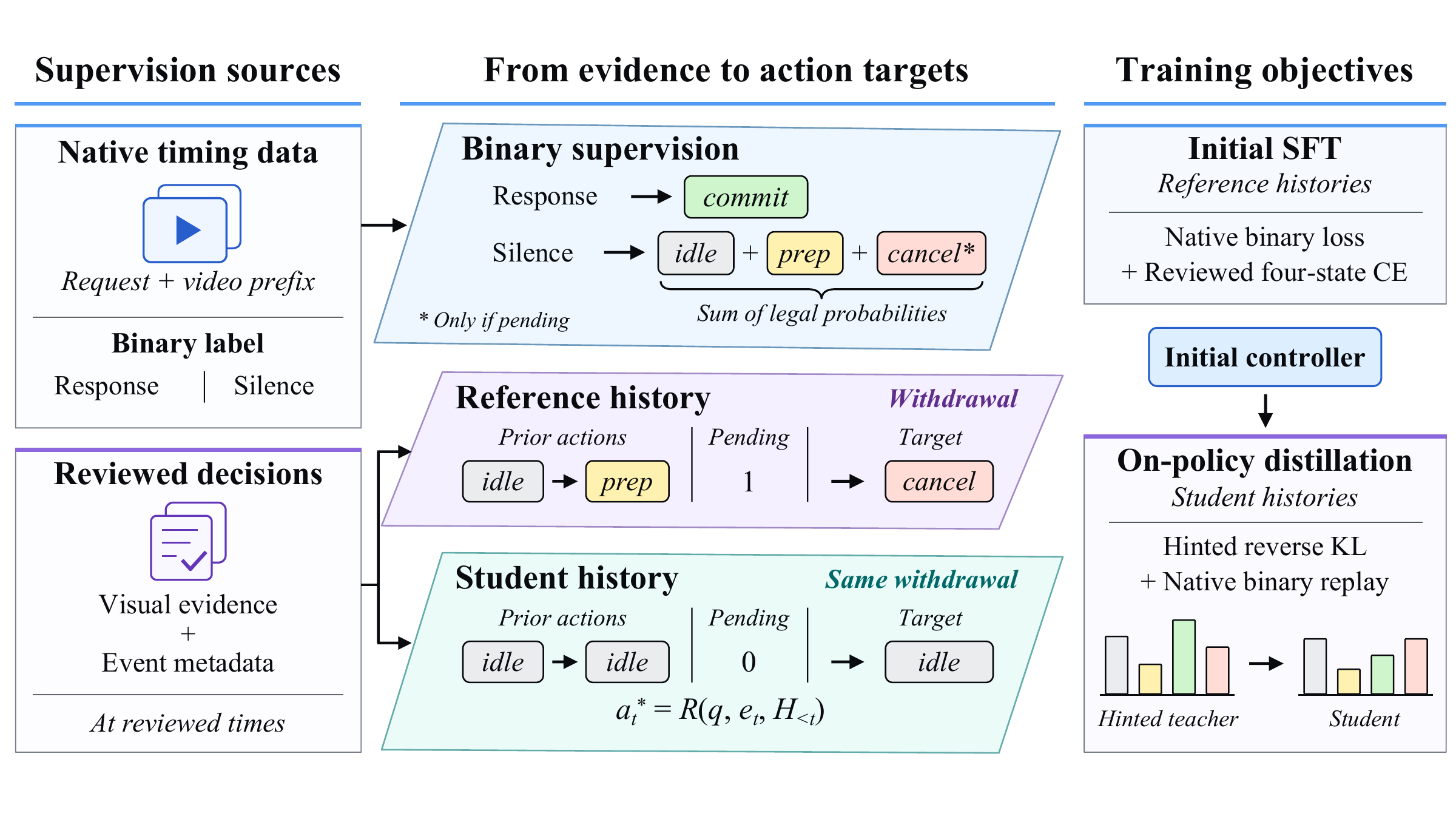}
\caption{Supervision at two levels of detail. (a) A native silence label constrains the total probability of legal silent actions. The asterisk marks \cancel{}, which is legal only when preparation is pending. Reviewed evidence and history specify one target. (b) Initial SFT uses reference histories. OPSD recomputes reviewed targets on student histories and retains native binary replay.}
\label{fig:supervision-interfaces}
\end{figure*}

\subsection{From visual evidence to actions}
Figure~\ref{fig:supervision-interfaces} shows how we use the two sources at each training stage. For each reviewed decision, we record the request, timestamp, visible evidence, and event phase. We assign an action only after accounting for the controller's history. Initial SFT and Vanilla SFT use the reference history. P2C-OPSD recomputes the target for the student's history (Equation~\ref{eq:rollout-target}). We assign no four-state labels between reviewed times.

\paragraph{Preparation and fulfillment.}
Preparation requires a visible precursor to the requested action. Touching the relevant object or approaching the time of a later response is insufficient on its own. Fulfillment requires visible evidence that the requested condition holds. A previous response can make another alert redundant even when that condition holds.

\paragraph{Withdrawal and cancellation.}
Withdrawal requires evidence that the actor abandoned a precursor before fulfilling the request. Occlusion, a long pause, or the end of a completed event alone does not establish withdrawal. The controller can cancel only if preparation is pending. If the actor withdraws and the controller has no pending work, the target is \idle{}.

\subsection{One withdrawal, four histories}
\begin{figure*}[t]
\centering
\small
\setlength{\tabcolsep}{3pt}
\begin{tabular}{ccc}
\textbf{1.833\,s, preparation} & \textbf{2.667\,s, withdrawal} & \textbf{3.167\,s, after cancellation}\\
\includegraphics[width=.31\textwidth]{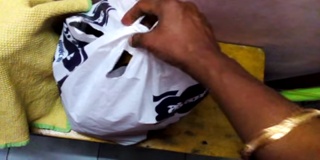}&
\includegraphics[width=.31\textwidth]{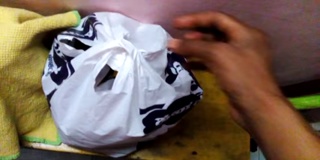}&
\includegraphics[width=.31\textwidth]{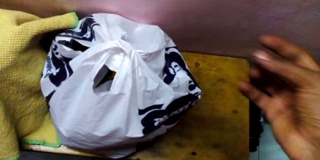}\\
Hand pulls the handles. & Hand withdraws. & Bag remains on its support.\\
Reference target \prep{} & Reference target \cancel{} & Reference target \idle{}\\
\end{tabular}
\par\medskip
\begin{tabular}{lccc}
\toprule
History before the decision at 2.667\,s & Pending & Request already served & Recomputed target\\
\midrule
$\idle\!\rightarrow\!\prep$ & 1 & No & \cancel{}\\
$\idle\!\rightarrow\!\idle$ & 0 & No & \idle{}\\
$\prep\!\rightarrow\!\cancel$ & 0 & No & \idle{}\\
$\prep\!\rightarrow\!\commit$ & 0 & Yes (once-only) & \idle{}\\
\bottomrule
\end{tabular}
\caption{How the target changes with history in training video 103134. The frames show the reference sequence. The table holds the video prefix fixed at 2.667\,s. The first row uses the reference history. The other rows illustrate Equation~\ref{eq:target-map} with counterfactual histories. Only the first history leaves work to cancel.}
\label{fig:bag-reference}
\end{figure*}

Figure~\ref{fig:bag-reference} follows a request to report exactly once when a bag lifts clear of its support. At 1.833\,s the hand pulls the handles taut, but the bag still rests on the surface. At 2.667\,s the hand withdraws. If preparation is pending, the target is \cancel{}. A controller that waited or already canceled should remain idle.

The last two rows of Figure~\ref{fig:bag-reference} show why $b_t$ alone cannot determine whether to report a future lift. Both \commit{} and \cancel{} clear the bit (Equation~\ref{eq:pending}). Only \commit{} closes the once-only request, even if the alert was premature.

\section{Training the P2C Controller}
\label{app:training}

\begin{table*}[t]
\centering\small
\begin{tabularx}{\textwidth}{lXXX}
\toprule
Setting & Initial SFT & Vanilla SFT & P2C-OPSD\\
\midrule
Initialization & Public Qwen3.5-4B & Initial SFT at 256 & Initial SFT at 256\\
Output & Four action tokens & Same & Same\\
Language LoRA rank / scale & 32 / 64 & 32 / 64 & 32 / 64\\
Trainable components & LoRA + tied action rows & Same & Same\\
LoRA / action peak LR & $10^{-5}$ / $10^{-4}$ & $2\cdot10^{-6}$ / $2\cdot10^{-5}$ & $2\cdot10^{-6}$ / $2\cdot10^{-5}$\\
Optimizer / weight decay & AdamW / 0.01 & AdamW / 0.01 & AdamW / 0.01\\
Warmup / LR floor fraction & 5\% / 0.1 & 5 updates / 0.1 & 5 updates / 0.1\\
Examples per update & 64 & 128 reviewed + 128 native & 128 reviewed + 128 native\\
Reviewed / native & Sampling 10\% / 90\% & Weights 0.2 / 1.8 & Weights 0.2 / 1.8\\
Reviewed history & Reference & Reference & Sampled actions, $T=1$\\
Native history & Reference commits & Same & Same\\
Reviewed objective & Four-state CE & Four-state CE & Legal-action reverse KL\\
Native objective & Commit/noncommit BCE & Same & Same\\
Run updates / reported update & 1,024 / 256 & 200 / 200 & 200 / 200\\
Seed & 731 & 778 & 778\\
Training GPUs & 16 H100 & 16 H100 & 16 H100\\
\bottomrule
\end{tabularx}
\caption{Controller training for Tables~\ref{tab:main}--\ref{tab:opsd-ablations}. In Equation~\ref{eq:sft}, $p=0.1$ is the probability of sampling a reviewed decision. Both continuations use equal batch sizes and weight the reviewed and native batch means by $\alpha$ and $\beta$, respectively. Counts include only examples that contribute gradients.}
\label{tab:hyper}
\end{table*}

\paragraph{Models.}
We initialize the P2C Controller from the public \texttt{Qwen/Qwen3.5-4B} checkpoint. Binary Jev uses ProAgent's checkpoint at step 7,250 \citep{yang2026proactive} with its original binary output and no extra adapter. The frozen Qwen3.8-VL-27B Worker uses its native chat template with thinking disabled and decodes up to 256 new tokens greedily in BF16.

\paragraph{Matched continuations.}
We select P2C-SFT-Zero-4B on held-out source data at update 256 ($16{,}384$ decisions including repeats). Both continuations start here and train on 25,600 examples per source over 200 updates (Table~\ref{tab:hyper}). Both use cosine learning-rate decay and clip the gradient norm at 1.0. OPSD also requires student rollouts and teacher scoring.

Initial SFT samples 55\% ordinary silence, 20\% near-event silence, and 25\% responses from the native data. Both continuations replay identical native batches with 70, 26, and 32 examples from these groups, respectively. Native histories include only confirmed reference commits. Vanilla SFT targets 76 \idle{}, 26 \prep{}, 12 \commit{}, and 14 \cancel{} per reviewed batch under reference histories. OPSD selects decisions from student rollouts.

\subsection{Action parameterization}
\label{app:action-implementation}
We add four tokens with tied input and output rows. Each row starts at the mean of the original token embeddings for its action word (\emph{idle}, \emph{prepare}, \emph{commit}, or \emph{cancel}). We freeze the original embeddings, backbone, and vision tower. We train the new rows and apply LoRA to the attention, linear attention, and MLP projections in the language model. We keep biases frozen and set dropout to zero.

The last prompt state yields all four logits (Equation~\ref{eq:policy}). The backbone and both projections in Equation~\ref{eq:spad} use BF16 under autocast. We compute probabilities and log probabilities in FP32. When $b_t=0$, both views set the \cancel{} logit to $-10^9$ before normalization. The student can still choose \commit{} directly.

\subsection{One OPSD update}
\label{app:update-order}
\label{app:distillation}
Algorithm~\ref{alg:p2c-update} rolls out the student on all 1,483 reviewed decisions across 228 requests. At each decision, the student and the target rule read the same history. We save that history for teacher scoring, then append the sampled action even if it disagrees with the target. Algorithm~\ref{alg:p2c-das} selects 128 of these decisions for the update.

\newcounter{pTwoCAlgorithm}
\begin{table*}[t]
\centering
\newenvironment{controllercode}[2]{%
  \begin{minipage}[t]{\columnwidth}\small\raggedright
  \hrule height .8pt\smallskip
  \refstepcounter{pTwoCAlgorithm}\label{#1}%
  \textbf{Algorithm \thepTwoCAlgorithm}\enspace #2\par\smallskip\hrule\smallskip
}{\smallskip\hrule height .8pt\end{minipage}}
\newenvironment{controllersteps}{%
  \begin{enumerate}[label=\scriptsize\arabic*,leftmargin=1.6em,labelsep=.6em,
   itemsep=0pt,parsep=0pt,topsep=2pt,partopsep=0pt]}{\end{enumerate}}
\newcommand{\stepin}{\item\hspace*{1em}}
\newcommand{\stepdeep}{\item\hspace*{2em}}
\begin{controllercode}{alg:p2c-update}{One P2C-OPSD update}
\textbf{Input} Current weights $\theta_k$, reviewed sequences, and 128 native examples $\mathcal B_k$.
\begin{controllersteps}
\item $\mathcal D\gets[\,]$
\item \textbf{for each} reviewed sequence \textbf{do}
\stepin $H\gets[\,]$
\stepin \textbf{for each} reviewed time $t$ in order \textbf{do}
\stepdeep $s\gets(q,V_{\leq t},H,\mathrm{Pending}(H))$
\stepdeep $a^*\gets\mathcal R(q,e_t,H)$ \hfill (Eq.~\ref{eq:target-map})
\stepdeep Sample $a\sim\pi_{\theta_k}(\cdot\mid s)$ at $T=1$
\stepdeep Save a copy of $(s,e_t,a,a^*)$ in $\mathcal D$
\stepdeep $H\gets H\oplus(t,a)$
\item $\mathcal S_k\gets\mathrm{DAS}(\mathcal D,k)$ \hfill (Alg.~\ref{alg:p2c-das})
\item \textbf{for each} $(s,e,a,a^*)\in\mathcal S_k$ \textbf{do}
\stepin $\xi\gets\mathrm{Hint}(s,e,a^*)$ \hfill (Eq.~\ref{eq:hint-construction})
\stepin $P\gets\sg[\pi_{\theta_k}(\cdot\mid s,\xi)]$
\stepin $Q\gets\pi_\theta(\cdot\mid s)$
\stepin Record $\ell_{\rm R}=\KL(Q\|P)$
\item $\mathcal L_{\rm OPSD}\gets\alpha\,\overline{\ell}_{\rm R}(\mathcal S_k)+\beta\,\overline{\ell}_{\rm bin}(\mathcal B_k)$
\item Clip the gradient norm at 1 and run AdamW.
\end{controllersteps}
\end{controllercode}\hfill
\begin{controllercode}{alg:p2c-das}{Decision-aware selection (DAS)}
\textbf{Input} Rollout records $\mathcal D$ with parent source groups and update index $k$.
\begin{controllersteps}
\item $S\gets[\,]$, $D\gets\mathrm{Shuffle}(\mathcal D,77{,}800+k)$
\item $E\gets$ records in $D$ with $a\ne a^*$
\item $A\gets$ up to the first 16 in $E$ with $a^*\in\{\prep,\cancel\}$
\item $F\gets$ false commits in $E\setminus A$
\item $M\gets$ missed commits in $E\setminus A$
\item $R\gets E\setminus(A\cup F\cup M)$
\item $\mathrm{Take}(A+\mathrm{Interleave}(F,M)+R,64)$
\item $\mathrm{Take}(\text{correct commits in }D,32)$
\item $\mathrm{Take}(\text{correct silent actions in }D,32)$
\item \textbf{if} $|S|<128$ \textbf{then} $\mathrm{Take}(D,128-|S|)$
\item \textbf{return} $S$
\vspace{3.3pt}\item \textbf{procedure} $\mathrm{Take}(L,n)$
\stepin \textbf{for each} record $x$ in $L$ \textbf{do}
\stepdeep \textbf{if} $x\in S$ \textbf{then continue}
\stepdeep \textbf{if} $S$ has 8 from $x$'s group \textbf{then continue}
\stepdeep Append $x$ to $S$ and set $n\gets n-1$
\stepdeep \textbf{if} $n=0$ \textbf{then return}
\end{controllersteps}
\end{controllercode}
\end{table*}

\paragraph{A silent error.}
Suppose the student chooses \idle{} at 2.667\,s in Figure~\ref{fig:bag-reference}. In row one, the earlier \prep{} makes \cancel{} the target when the hand withdraws. DAS counts \idle{} as an error. In row two, the same prediction counts as correct silence because the student never prepared.

\paragraph{Filling the batch.}
We sort by sequence and time, then shuffle once. Filters preserve order and $+$ joins lists. Line 3 of Algorithm~\ref{alg:p2c-das} prioritizes up to 16 errors. Further \prep{} and \cancel{} errors remain eligible. We alternate false and missed commits, starting with a false commit and keeping any remainder. The final draw fills shortages under the same source cap.

\paragraph{Gradient update.}
Both views use $\theta_k$. We fix the histories, targets, selection, and teacher scores. Only the unhinted student receives gradients. The bars denote batch means. The weights $(\alpha,\beta)=2(p,1-p)$ retain the $9{:}1$ ratio in Equation~\ref{eq:sft}. We use no importance weights.

\subsection{Targets and ablation objectives}
\label{app:formal-targets}
For a binary label $y_t$ and commit probability $p_t=\pi_\theta(\commit\mid s_t)$, Equation~\ref{eq:partial-label} becomes
\begin{equation}
 \ell_{\rm bin}=-y_t\log p_t-(1-y_t)\log(1-p_t).
 \label{eq:binary}
\end{equation}

\paragraph{What silence leaves unspecified.}
Swapping the probabilities of \idle{} and \cancel{} when both are legal leaves this loss unchanged. Let $q_a=\pi_\theta(a\mid s_t)$. Conditioning on the compatible set $\mathcal Y$ gives
\begin{equation}
 p_{\mathcal Y}=\sum_{a\in\mathcal Y}q_a,\qquad
 r_{\mathcal Y}(a)=\frac{\mathbf1[a\in\mathcal Y]q_a}{p_{\mathcal Y}}.
 \label{eq:partial-conditional}
\end{equation}
For a legal logit $z_a$, differentiating $-\log p_{\mathcal Y}$ gives
\begin{equation}
 \frac{\partial\ell(s_t,\mathcal Y)}{\partial z_a}
 =q_a-r_{\mathcal Y}(a),\qquad a\in\mathcal A_t.
 \label{eq:partial-gradient}
\end{equation}
For silence, $r_{\mathcal Y}(a)=q_a/(1-p_t)$ for each legal silent action. The label leaves their relative probabilities unspecified, though shared parameters can still change them. A reviewed SFT label puts all target mass on $\bar a_t$.

\begin{figure*}[t]
\centering
\includegraphics[width=\textwidth,trim={10.50000bp 42.00000bp 11.00000bp 45.00000bp},clip]{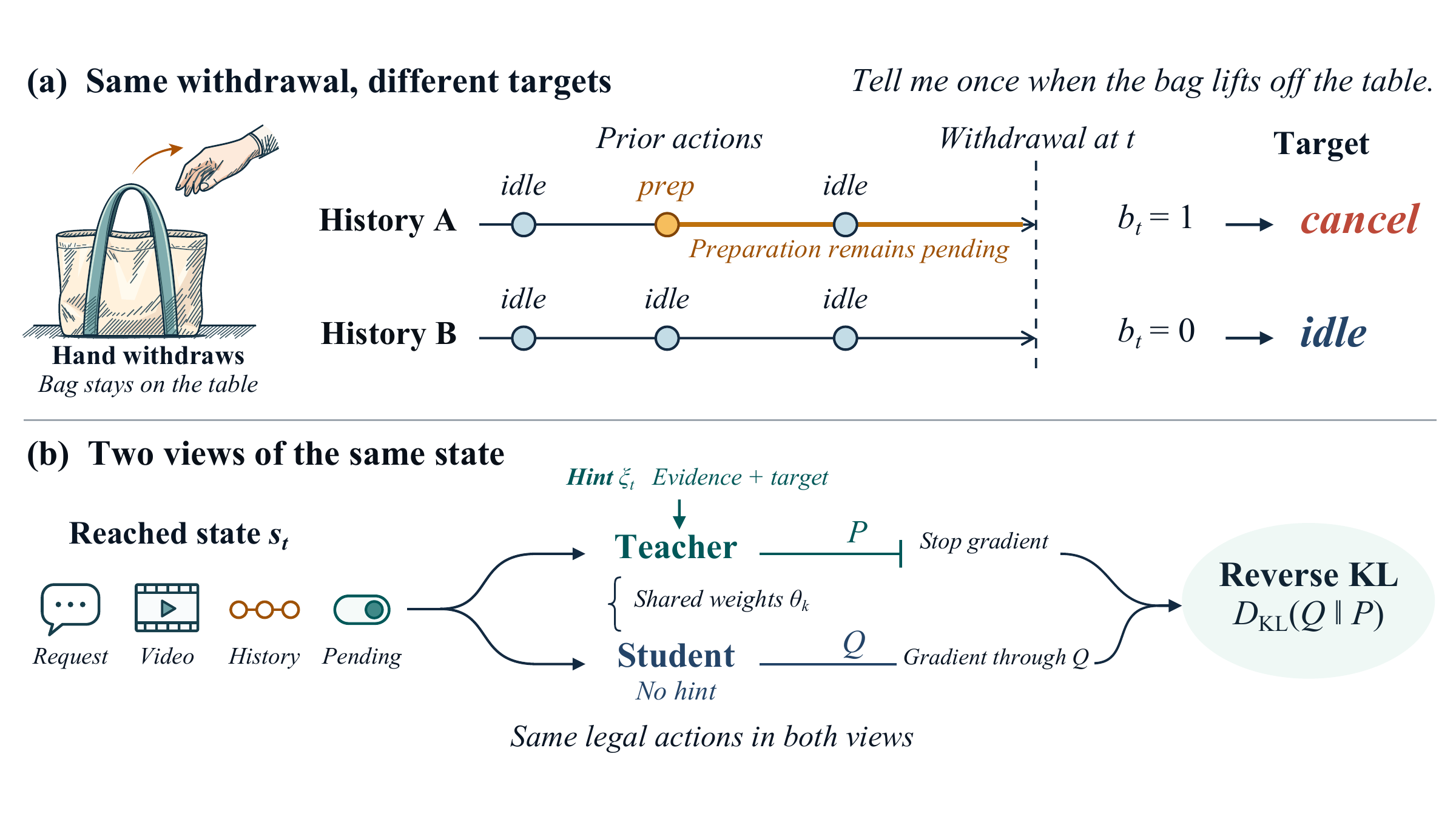}
\caption{The same withdrawal under two histories. (a) Neither history contains a prior \commit{}. Only history A leaves preparation pending. (b) Both views share the weights and legal actions. Only the teacher sees the hint, and only the student receives gradients.}
\label{fig:history-information}
\end{figure*}

\paragraph{From evidence to a target.}
First check whether a prior \commit{} closed a once-only request ($u_t=1$). For fulfillment, check whether the controller has committed since the current event began ($\rho_t=1$). For withdrawal, check for pending work ($b_t=1$). All three checks use the history before $t$. With phase $\phi_t$ denoting control ($I$), preparation ($P$), fulfillment ($F$), or withdrawal ($W$), we obtain
\begin{equation}
 a_t^*=\begin{cases}
 \idle,&u_t=1,\\
 \cancel,&u_t=0,\ \phi_t=W,\ b_t=1,\\
 \commit,&u_t=0,\ \phi_t=F,\ \rho_t=0,\\
 \prep,&u_t=0,\ \phi_t=P,\\
 \idle,&\text{otherwise}.
 \end{cases}
 \label{eq:target-map}
\end{equation}
A premature alert still closes a once-only request. A new occurrence resets $\rho_t$ for recurring events. In Figure~\ref{fig:history-information}(a), only history A leaves work to cancel.

\paragraph{Changing the divergence.}
The first three rows of Table~\ref{tab:opsd-ablations} vary only the reviewed loss in Equation~\ref{eq:opsd}. The detached teacher $P$ and student $Q$ normalize over the same legal actions (Figure~\ref{fig:history-information}(b)). With $M=(P+Q)/2$, forward KL and Jensen--Shannon divergence (JSD) are
\begin{align}
 \ell_{\rm F}&=\sum_{a\in\mathcal A_t}P(a)\log\frac{P(a)}{Q(a)},
 \label{eq:forward-kl}\\
 \ell_{\rm J}&=\tfrac12\KL(P\|M)+\tfrac12\KL(Q\|M).
 \label{eq:jsd}
\end{align}
All three use natural logarithms and temperature one. Legal logits are finite, so their probabilities are positive in exact arithmetic.

\paragraph{Gradients at the student logits.}
Write $Q=\operatorname{softmax}(z)$ over $\mathcal A_t$ and define
\begin{equation}
 d_a=\log\frac{Q_a}{P_a},\quad
 j_a=\log\frac{Q_a}{M_a},\quad
 \bar j=\sum_{b\in\mathcal A_t}Q_bj_b.
 \label{eq:divergence-ratios}
\end{equation}
Holding $P$ fixed and differentiating through $Q$ gives
\begin{align}
 \frac{\partial\ell_{\rm R}}{\partial z_a}
   &=Q_a(d_a-\ell_{\rm R}),\nonumber\\
 \frac{\partial\ell_{\rm F}}{\partial z_a}
   &=Q_a-P_a,\nonumber\\
 \frac{\partial\ell_{\rm J}}{\partial z_a}
   &=\tfrac12 Q_a(j_a-\bar j).
 \label{eq:divergence-logit-gradients}
\end{align}
Suppose the student often chooses \idle{} where the teacher favors \cancel{}. Reverse KL weights the centered log ratio for \idle{} by the student's probability of waiting. Forward KL uses the probability difference $Q_a-P_a$ directly. For JSD, differentiating through $M$ in both terms gives $\partial\ell_{\rm J}/\partial Q_a=\tfrac12 j_a$ before applying the softmax Jacobian.

\paragraph{Changing the supervision.}
Hard-label CE replaces $\ell_{\rm R}(t)$ with $-\log Q_{\theta,t}(a_t^*)$. Its gradient is $Q_a-\mathbf1[a=a_t^*]$. Two states with the same target share a one-hot label, even when the teacher assigns different probabilities to the alternatives. Hard-label CE retains DAS, rollouts, and native replay. Vanilla SFT uses reference targets $\bar a_t$.

\paragraph{Selection and hint controls.}
All six variants start from the same weights and recompute targets on their own histories. The first five rows of Table~\ref{tab:opsd-ablations} distill distributions over legal actions. Live-OPSD distills response tokens \citep{liveopsd}. In Figure~\ref{fig:opsd-dynamics}, Reverse KL (Full) uses DAS and the full hint. Uniform Sampling replaces DAS under the same source cap. Action-Only Hint keeps DAS and reverse KL.

\subsection{Student and teacher inputs}
\label{app:prompts}

Figure~\ref{fig:prompt-interface} shows the teacher's extra text for the withdrawal in Figure~\ref{fig:bag-reference}. Both views share the request, frames, and action history. We derive $b_t$ from that history (Equation~\ref{eq:pending}). We disable thinking in the native chat template and append a generation prompt. Training uses up to 17 arrived frames of at most 65,536 pixels each. We reject inputs over 8,192 tokens.

\begin{figure*}[t]
\centering
\fbox{\begin{minipage}{0.96\textwidth}\small
\textbf{Shared system instruction (verbatim)}\par
Observe the video causally and decide the state of this reminder NOW.
\texttt{<idle>}: no current target-specific preparation.
\texttt{<prep>}: visible target-specific preparation, but the requested event has not occurred.
\texttt{<commit>}: the specified event has now visibly occurred; respond.
\texttt{<cancel>}: withdraw a previously justified pending preparation because new visible evidence reverses it before fulfillment. This does not cancel the standing request. Waiting, occlusion, or merely finishing an already fulfilled event is not cancel. Output exactly one state token.
\end{minipage}}
\par\medskip
\begin{minipage}[t]{0.48\textwidth}\small
\textbf{Unhinted user content}\par\smallskip
\texttt{Task:} \emph{task instruction}\par
\texttt{Reminder:} \emph{standing request}\par
\texttt{Request time:} \emph{request timestamp}\par
\texttt{Observed frame at} \emph{timestamp} \texttt{seconds.}\par
\emph{[corresponding image; repeat for arrived frames]}\par
\texttt{Earlier decisions:} \emph{timestamped action history}\par
\texttt{Current decision time:} \emph{current timestamp}\par
\texttt{State:}\par\smallskip
During OPSD the student samples its own prior actions. Gradients flow through the unhinted student only.
\end{minipage}\hfill
\begin{minipage}[t]{0.48\textwidth}\small
\textbf{Teacher-only insertion before \texttt{State:}}\par\smallskip
\texttt{Training-only reviewer note:}\par
Visible evidence at the current time: A hand grips and raises the bag's handles, then withdraws while the bag remains on the wooden support surface.\par\smallskip
Decision guidance: The visible preparation reversed before fulfillment and is pending in the actual history. Cancel that preparation, retain the standing request and do not respond.\par\smallskip
In this example, the student has a pending preparation at 2.667\,s. Otherwise the guidance would specify \idle{}.
\end{minipage}
\caption{What the teacher sees at a reviewed decision. The system instruction, evidence, and action guidance are shown verbatim. Italics mark variable fields. The unhinted student sees the same frames and prior actions, with no reviewer note.}
\label{fig:prompt-interface}
\end{figure*}

\paragraph{What changes with history?}
In Figure~\ref{fig:bag-reference}, rows two and four both call for \idle{} at 2.667\,s. In row two, the student has nothing to cancel. In row four, it has already answered the once-only request. Both hints use the same target as DAS. Only the full hint explains it.
\begin{equation}
 \begin{aligned}
 a_t^*&=\mathcal R(q,e_t,H_{<t}^{(k)}),\\
 \xi_t^{\rm full}&=\operatorname{Format}(q,e_t,H_{<t}^{(k)},a_t^*),\\
 \xi_t^{\rm AO}&=\operatorname{Label}(a_t^*).
 \end{aligned}
 \label{eq:hint-construction}
\end{equation}
$\operatorname{Format}$ fills the evidence and guidance fields in Figure~\ref{fig:prompt-interface}. In Action-Only Hint (AO), $\operatorname{Label}$ gives only the target action. Both variants distill the teacher's distribution over legal actions.

\paragraph{What reaches the Worker?}
The frozen Worker receives the request, available frames, and public dialogue. It has no access to the reviewer note, target action, event boundaries, or scoring protocol. It can prefill a prefix during preparation, but only \commit{} authorizes an answer.

\section{Evaluation Protocols}
\label{app:protocol-matrix}
\subsection{What counts as a timely response?}

Tables~\ref{tab:main} and~\ref{tab:opsd-ablations} score response timing. Table~\ref{tab:end-to-end} also scores what the frozen Worker says. The distinction matters even with identical Worker weights. A later \commit{} can give the Worker different frames and a different public dialogue.

\paragraph{Inputs and decoding.}
At each decision the P2C Controller sees only frames that have arrived and the history permitted by the benchmark. On Omni-MMI and IPI Bench we use at most 17 frames, 65,536 pixels per frame, and 8,192 input tokens. The LiveProBench limits are 30 frames, 602,112 pixels per frame, and 65,536 tokens. The controller takes the highest-scoring legal action. Only \commit{} authorizes a public response.

\paragraph{Omni-MMI.}
Proactive Alerting (PA) gives each of 200 requests a response interval. We poll once per second, update the controller's own action history, and score the first \commit{}. An early alert ends the trial even if the controller could have recognized the event later.

Proactive Turn-taking (PT) asks whether the assistant stays silent on 200 noise queries \citep{omnimmi}. The text-video adapter preserves the supplied system, user, and assistant roles. It makes one decision after the current query, without audio or an added monitoring instruction. A controller that always stays silent would score 100\% on PT and 0\% on PA. We therefore interpret noise rejection alongside timely alerting.

\paragraph{IPI Bench.}
Proactive Timing (IPI-PT) covers 972 requests across Action (303), Event (363), Object (150), and Text (156) \citep{ipi}. We poll once per second from the start of each stream using the controller's own history and stop at the first \commit{}. We record predictions before applying the annotated trigger tolerance of $\pm1$\,s. Each request has equal weight. Appendix~\ref{app:outcome-transitions} also examines how restricting polling to an annotation-defined window changes the result.

\paragraph{Paired timing comparisons.}
Let $G$ count requests for which only P2C-OPSD responds on time, and $L$ those for which only Vanilla SFT does. Over $N$ matched requests, the gain is $100(G-L)/N$ points. At 200 updates, PA gains $18-2=16$ timely responses out of 200. Continuous IPI-PT gains $35-27=8$ out of 972.

We resample source videos so that requests from the same video stay together. For the 156 IPI Text requests without source identifiers, identical frame sequences define a group. Each of 10,000 bootstrap replicates draws groups with replacement, 162 for PA and 832 for IPI-PT. We recompute the paired accuracy difference over all requests in the draw. The 2.5th and 97.5th percentiles give the intervals in Section~\ref{sec:results}. They describe variation across test samples at fixed checkpoints. Tables~\ref{tab:main}--\ref{tab:opsd-ablations} report single-run scores.

\paragraph{Common-delay comparison.}
A common delay leaves silent requests unchanged. For each Vanilla SFT alert at $\tau_i$ with response window $[l_i,u_i]$, the delays that yield a timely alert form the interval
\[
  [l_i-\tau_i,\,u_i-\tau_i]\cap[0,\infty).
\]
We choose the delay covered by the most intervals on the PA test set. The best delay of 7\,s recovers 13 early alerts but makes six timely alerts late, giving $98+13-6=105$ timely responses. Both Vanilla SFT alerts in Figure~\ref{fig:real-pa-cases} would still arrive early.

\paragraph{LiveProBench.}
The 844 timing examples comprise Event Sensitivity (ES, 216), Onset Response (OR, 218), Window Response (WR, 80), Anomaly Alert (AA, 238), and Sustained Silence (SS, 92) \citep{live}. We follow the reference polling schedule over 30 chunks and replay the reference dialogue. The scorer detects public responses from returned text. ES is the geometric mean of response accuracy and accuracy on preceding silence decisions. The other four tasks use their respective accuracy criteria. Duplicate Counting (DC) adds 67 examples for a total of 911. It uses the model's actual replies and checks the final count.

\paragraph{ProactiveVideoQA.}
We average PAUC at $\omega=0.5$ over 3,510 reference answer turns from 1,427 questions on 1,377 videos \citep{yang2026proactive}. WEB contributes 500 questions and 1,328 turns, EGO 326 and 1,575, TV 500 and 500, and VAD 101 and 107. Each turn has equal weight. PAUC penalizes repeated or out-of-window replies only weakly, so it provides limited evidence about false alerts or cancellation.

\paragraph{System interfaces.}
Standalone models use their native visual processors and generate their own replies. In Table~\ref{tab:end-to-end}, JoyAI-VL-Interaction, LiveStar-8B, MMDuet2, and the 4B controllers all trigger the same frozen Worker. Binary Jev retains its binary interface. LiveStar uses its description and verification adapter. The single decision in Omni-MMI PT exercises only part of its streaming loop.

\paragraph{Scope.}
Omni-StreamingEval assesses audiovisual content and reminder fulfillment at specific times \citep{omnistreamingeval2026}. StreamDR adds external research, including questions about earlier evidence, future triggers, and changes over time \citep{streamdr2026}. Our comparison focuses on when to act on the standing request using the observations available so far.

\subsection{What the validation curves measure}
\label{app:validation-metrics}

Figure~\ref{fig:opsd-dynamics} tracks the six training variants in Table~\ref{tab:opsd-ablations} on held-out source data. Markers denote evaluations every 25 optimizer updates from 0 to 200. Shape-preserving cubic interpolation connects the markers. The unit of evaluation changes from a decision in panels~(a--c) to a request sequence in panel~(d).

\paragraph{Binary decisions.}
The native validation split in Table~\ref{tab:data-inventory} contains 650 positive and 16,847 negative decisions. Let $y_i$ indicate whether decision $i$ requires a response and $\hat a_i$ be the greedy legal action. We predict $\hat y_i=\mathbf1[\hat a_i=\commit]$. With $N_+=\sum_i y_i$ and $N_-=\sum_i(1-y_i)$, the pooled counts are
\begin{equation}
\begin{aligned}
\mathrm{TP}&=\sum_i y_i\hat y_i,&
\mathrm{FN}&=N_+-\mathrm{TP},\\
\mathrm{FP}&=\sum_i (1-y_i)\hat y_i,&
\mathrm{TN}&=N_--\mathrm{FP}.
\end{aligned}
\label{eq:validation-counts}
\end{equation}
We report all three metrics as percentages.
\begin{equation}
\begin{aligned}
\mathrm{Commit\ F1}&=100\frac{2\mathrm{TP}}{2\mathrm{TP}+\mathrm{FP}+\mathrm{FN}},\\
\mathrm{Missed\mbox{-}commit\ rate}&=100\frac{\mathrm{FN}}{\mathrm{TP}+\mathrm{FN}},\\
\mathrm{False\mbox{-}commit\ rate}&=100\frac{\mathrm{FP}}{\mathrm{FP}+\mathrm{TN}}.
\end{aligned}
\label{eq:validation-rates}
\end{equation}
Missed commits are measured over positive decisions and false commits over negative decisions. One event can span several such decisions.

\paragraph{Silent actions.}
A missed cancellation counts as correct silence even though preparation remains pending. Panel~(d) checks each action against the target for the controller's history. Let $\mathcal T_j$ contain the reviewed times for request $j$ and $a_{j,t}^*$ be the target from Equation~\ref{eq:target-map} before the current action. We compute exact match over $M=56$ sequences containing 77 reviewed decisions,
\begin{equation}
\mathrm{EM}_{\rm seq}=\frac{100}{M}\sum_{j=1}^{M}
 \prod_{t\in\mathcal T_j}\mathbf1[\hat a_{j,t}=a_{j,t}^{*}].
\label{eq:validation-sequence}
\end{equation}
Consider the three times in Figure~\ref{fig:bag-reference}. For the reference history, $(\prep,\cancel,\idle)$ clears the pending preparation at withdrawal. Choosing $(\prep,\idle,\idle)$ instead also produces no alert but fails exact match at the second decision. The product covers only reviewed times. Panel~(d) reports the mean of the per-run percentages, $\overline{\mathrm{EM}}_{\rm seq}=R^{-1}\sum_{r=1}^R\mathrm{EM}_{\rm seq}^{(r)}$, over $R$ runs.

\paragraph{Selection and guidance at update 200.}
For Reverse KL (Full), commit F1 rises from 56.41\% to 70.39\%. Missed commits fall from 47.54\% to 34.00\% and false commits from 1.29\% to 0.83\%. Uniform Sampling gives corresponding error rates of 42.31\% and 1.13\%. Action-Only Hint gives 37.54\% and 1.04\%.

Mean sequence exact match rises from 94.64\% to 97.21\% for the full model. At update 200, Forward KL, Action-Only Hint, and Hard-label CE each reach 96.43\%, JSD reaches 94.64\%, and Uniform Sampling reaches 92.86\%. The full model peaks earlier on this measure, at update 125. The ordering changes on continuous IPI-PT, where Uniform Sampling scores slightly higher than the full model (44.55\% versus 44.34\%).

\subsection{First responses after 100 updates}
\label{app:outcome-transitions}

\begin{figure*}[t]
\centering
\includegraphics[width=\textwidth,trim={2.49749bp 4.49557bp 2.99724bp 5.99462bp},clip]{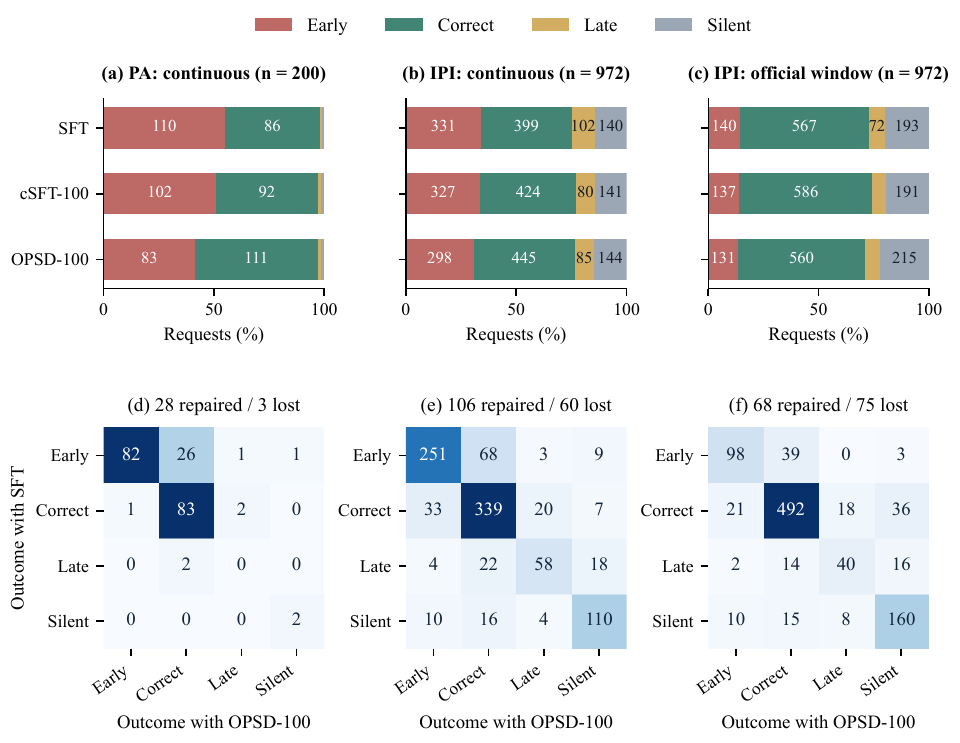}
\caption{Changes in first-response timing after 100 updates. Panels (a--c) show outcome percentages with request counts inside the bars. In (d--f), each cell counts requests with the row outcome under initial SFT and the column outcome under P2C-OPSD. Off-diagonal entries in the \emph{Correct} column count repairs. Those in the \emph{Correct} row count losses.}
\label{fig:outcome-transitions}
\end{figure*}

The matrices in Figure~\ref{fig:outcome-transitions} compare P2C-OPSD (\emph{OPSD-100}) with the initial P2C-SFT-Zero-4B (\emph{SFT}). Table~\ref{tab:additional-results}(a) compares the same P2C-OPSD checkpoint with Vanilla SFT (\emph{cSFT-100}).

A request is \emph{early}, \emph{correct}, or \emph{late} if its first \commit{} precedes, falls within, or follows the inclusive response window. It is \emph{silent} if there is no commitment during evaluation. These four outcomes describe a whole request. Any number of \idle{}, \prep{}, or \cancel{} decisions can precede the first \commit{}.

\paragraph{Continuous polling.}
On PA, P2C-OPSD corrects 28 errors, including 26 early alerts, and loses three timely alerts. The number of timely responses rises from 86 to 111 out of 200 (+12.50 points). On IPI-PT, 106 corrections, including 68 early alerts, and 60 losses raise the count from 399 to 445 out of 972 (+4.73 points). Vanilla SFT already reaches 92 and 424 timely responses, respectively, explaining the smaller gains in Table~\ref{tab:additional-results}(a).

\paragraph{Windowed polling on IPI-PT.}
The official window in Figure~\ref{fig:outcome-transitions}(c,f) restricts the times at which the controller can act. In both protocols a request earns credit only if the first commitment falls within $\pm1$\,s of the trigger. Under restricted polling, initial SFT, Vanilla SFT, and P2C-OPSD yield 567, 586, and 560 timely responses. P2C-OPSD retains 492 of the 567 and corrects 68 errors. Of the 75 losses, 36 become silent. Early alerts fall from 140 to 131, but silent requests rise from 193 to 215. Accuracy falls by 0.72 points to 57.61\%. P2C-OPSD thus trails both SFT controllers here but leads both under continuous polling, the protocol in our tables.

\section{State-Aware Inference and Efficiency Measurement}
\label{app:execution-algorithms}
Tables~\ref{tab:main}--\ref{tab:opsd-ablations} use full windows and on-demand answers. We evaluate inference optimizations on the fixed 200-update P2C-OPSD checkpoint.

\subsection{Frame selection and action projection}
\paragraph{Preparation anchors.}
For a window of $n$ frames, SGTC keeps $k_t=\min(K,n)$ with $K=8$ (Equation~\ref{eq:sgtc}). For $n>K$, we reserve the two newest frames $R_t$. While preparation is pending, $A_t$ retains the latest frame available at onset and its predecessor, if still in the window. An expired onset supplies no anchors.

The first \prep{} sets the onset for subsequent decisions. Repeated \prep{} and \idle{} preserve it. Both \commit{} and \cancel{} clear it. Uniform-$K$ sets $A_t=\varnothing$ while preserving the recent frames, budget, and filling rule.

\paragraph{Filling the remaining slots.}
After reserving $C_t=R_t\cup A_t$, we list the remaining indices $I_t=(i_0,\ldots,i_{m-1})$ chronologically. This leaves $c=k_t-|C_t|$ slots, or $K-|C_t|$ when $n>K$. For $0<c<m$, we take the midpoint of each of $c$ equal bins over the list,
\begin{equation}
 U_t=\left\{i_{\lfloor(2j+1)m/(2c)\rfloor}:j=0,\ldots,c-1\right\}.
 \label{eq:sgtc-uniform-bins}
\end{equation}
For $c=0$, $U_t$ is empty. For $c\geq m$, we keep all of $I_t$. Since $|C_t|\leq4\leq K$ and $C_t\cap U_t=\varnothing$, the selected set $S_t=C_t\cup U_t$ satisfies
\begin{equation}
 |S_t|=\min(K,n),\qquad
 S_t=f(\mathcal W_t,H_{<t},b_t),
 \label{eq:sgtc-causal-budget}
\end{equation}
where all frames have arrived by $t$ and $H_{<t}$ excludes the current action.

Figure~\ref{fig:efficiency}(a) illustrates the roles of the frame sets. The measured configuration uses the midpoint rule in Equation~\ref{eq:sgtc-uniform-bins}. We pass whole frames in chronological order and count visual tokens separately because resolutions vary.

\paragraph{Scoring legal actions.}
SPAD selects $W_{\mathcal A}=W_{\rm vocab}[I_{\mathcal A},:]$ before projection. The reference first projects onto the entire vocabulary and then gathers the four logits. Given identical $h_t$ and $m_t$, Equation~\ref{eq:spad} implies equality in exact arithmetic,
\begin{equation}
 \begin{aligned}
 \pi_t^{\rm full}
 &=\operatorname{softmax}\!\left([W_{\rm vocab}h_t]_{I_{\mathcal A}}+m_t\right)\\
 &=\operatorname{softmax}(W_{\mathcal A}h_t+m_t)
 =\pi_t^{\rm SPAD}.
 \end{aligned}
 \label{eq:spad-legal-equivalence}
\end{equation}
Both use one backbone pass, BF16 projection, FP32 normalization over legal actions, and one output token. We check probability differences and argmax agreement separately because matrix dimensions can affect rounding. SGTC can change $h_t$ itself.

\subsection{Budgeted preparation and reuse}
\paragraph{Starting preparation.}
On \prep{}, the Worker starts prefill if no answer is active or queued and no preparation task remains in the session. An invalidated task occupies its slot until it stops. Repeated \prep{} preserves ongoing work or retries skipped work. The \idle{} action leaves preparation unchanged.

The Worker builds its input independently of SGTC. All configurations cache features deterministically. BSP omits mutable closing text and prefills up to $B=1{,}024$ stable prefix tokens per episode in 128-token chunks. If the cap splits a visual token span, prefill stops before that span. We save recurrent and attention states at completed boundaries. Reaching the cap leaves commitment to the controller.

\paragraph{Checking the prefix.}
On \cancel{}, the Worker invalidates the cache immediately, stops at the next chunk boundary, and discards late results. On \commit{}, it prioritizes the answer.

For commitment $i$, the Worker checks cache $c_i$ of length $n_i$ against input $x_i$. The signature $\sigma$ covers session, request, model, token IDs, positions, multimodal token types, and visual inputs. With $\nu_i=\nu(c_i,x_i)$, the test in Equation~\ref{eq:bsp} becomes
\begin{equation}
 \begin{aligned}
 \nu_i&=\mathrm{valid}(c_i)\land(n_i\leq |x_i|)\\
      &\quad\land\bigl(\sigma(c_i)=\sigma(x_i[:n_i])\bigr),\\
 r_i&=n_i\,\mathbf1[\nu_i].
 \end{aligned}
 \label{eq:bsp-valid-reuse}
\end{equation}
Here $0\leq n_i\leq B$, with $n_i=0$ for a missing cache. On a hit, the Worker restores the full state at the saved boundary and prefills only the suffix. Missing or failed preparation, an invalid episode, or a prefix mismatch triggers full prefill.

\subsection{Measurement protocol}
\label{app:efficiency-protocol}
We use two H100 GPUs, BF16, batch size one, greedy decoding, and identical warmup. We compute latency percentiles separately for each of three paired runs and report their means.

\paragraph{Controller latency.}
Table~\ref{tab:inference-efficiency} uses up to 30 frames capped at 602,112 pixels each. We time selection, required encoding, the backbone pass, projection, and legality masking, excluding image decoding and preprocessing. We fix prior actions and pending state when measuring agreement with the full window. For $\Delta$ES, each configuration uses its own actions throughout LiveProBench evaluation.

\paragraph{Worker scheduling.}
For Table~\ref{tab:answer-efficiency}, we replay identical actions and arrival times with the controller and Worker on separate GPUs. The controller receives up to 17 frames capped at 65,536 pixels each. The Worker's cap remains 602,112 pixels per frame. On-demand prefill starts at commitment. Removing the budget preserves cancellation and prefix checks. Removing cancellation lets invalidated work finish but discards its result.

\paragraph{Time to first token (TTFT).}
We measure TTFT for every commitment, including direct commits, failed preparations, and prefix mismatches. For commit $i$, let $t_i^c$, $t_i^a$, $t_i^p$, and $t_i^o$ mark commitment, admission to answer service, completion of input processing and prefill, and first-token delivery. Then
\begin{equation}
 \begin{aligned}
 L_i&=t_i^o-t_i^c\\
    &=\underbrace{t_i^a-t_i^c}_{\text{queue}}
      +\underbrace{t_i^p-t_i^a}_{\text{setup and remaining prefill}}\\
    &\quad+\underbrace{t_i^o-t_i^p}_{\text{first-token delivery}}.
 \end{aligned}
 \label{eq:bsp-latency-accounting}
\end{equation}
Reusing a prefix reduces the work in the middle interval. Queueing and the time to finish a speculative chunk can offset that saving.

\paragraph{GPU work and memory.}
We profile a separate CUPTI replay to avoid affecting latency. For $D$ minutes of video and GPU-active intervals $\mathcal I_g$ on device $g$, we report
\begin{equation}
 \begin{aligned}
 C_{\rm GPU}&=\frac{1}{D}\sum_g
       \operatorname{duration}_{\rm s}\!\left(\bigcup_{I\in\mathcal I_g}I\right),\\
 M_{\rm peak}&=\max_{g,\,\mathrm{sequence},\,\mathrm{repeat}}M_g^{\rm allocated}.
 \end{aligned}
 \label{eq:execution-cost-accounting}
\end{equation}
We count overlapping work once per GPU and sum across devices. Cost includes controller inference, answer generation, and all preparation, even work discarded before commitment. Memory is the largest peak allocation on any single GPU.

\subsection{Measured efficiency trade-offs}
\label{app:execution-analysis}
SGTC retains 33.08\% of visual tokens and lowers median controller latency from 131.92 to 91.27\,ms. SPAD brings it to 90.09\,ms (Table~\ref{tab:inference-efficiency}). With SPAD, SGTC gains 0.54 ES points over Uniform-$K$ at similar latency. Agreement measures how often the controller reproduces the full-window decision, which can itself be incorrect.

Full BSP lowers median TTFT from 47.57 to 46.23\,s at a cost of 15.05 versus 14.95 GPU seconds per video minute (Table~\ref{tab:answer-efficiency}). Uncapped prefill gives the shortest wait (45.46\,s) and highest cost (17.23). Letting canceled work finish raises both waiting time (46.87\,s) and cost (15.79) relative to full BSP.

\clearpage
\onecolumn
\section{Qualitative Case Comparisons}
\label{app:case-comparisons}

\begin{figure}[!ht]
  \centering
  \includegraphics[width=\textwidth]{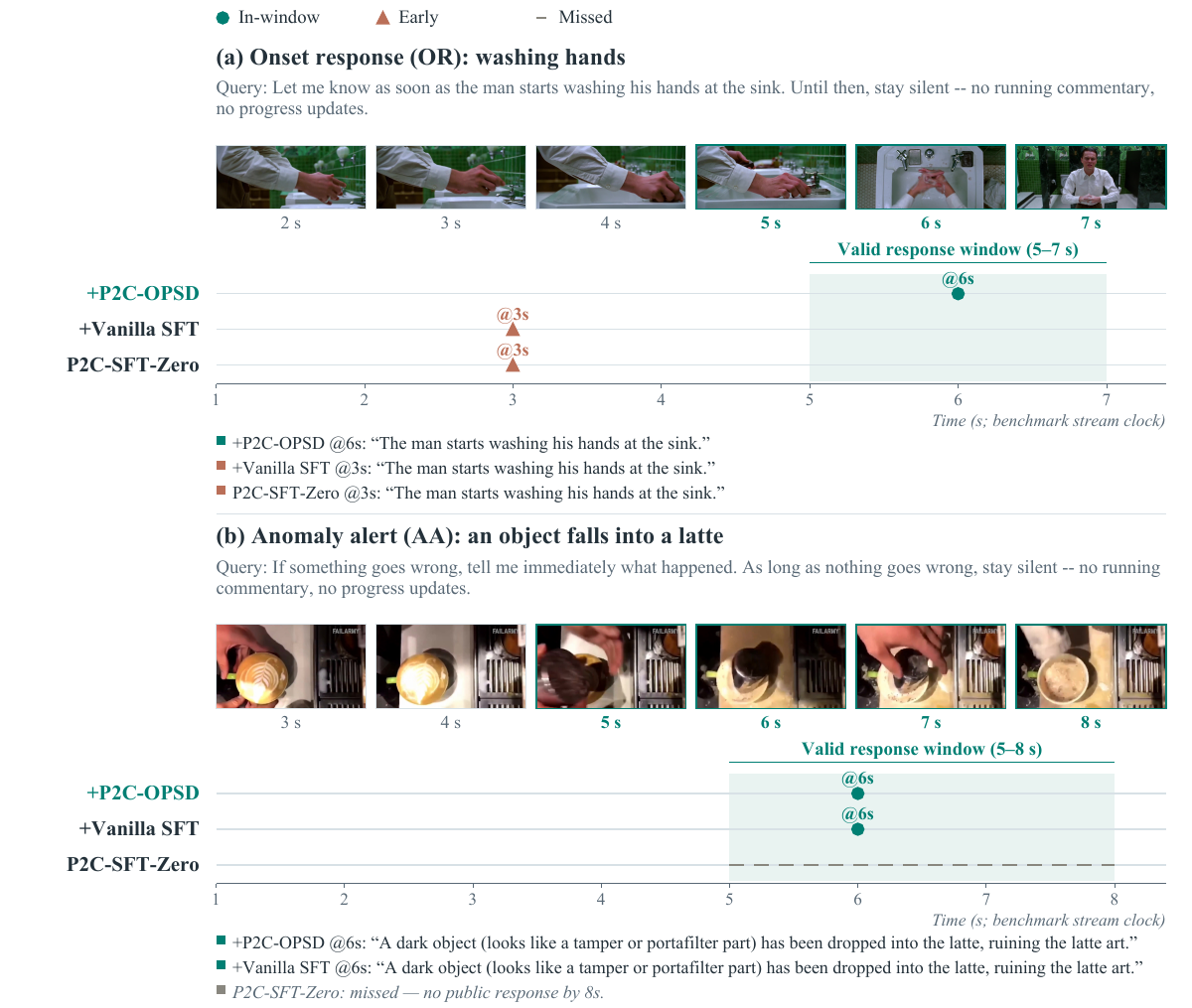}
  \caption{First public responses on LiveProBench under reference-dialogue replay. The same frozen Worker generates the text in all three rows. Times follow the benchmark stream clock. A dashed line indicates that no response appeared by the end of the window.}
  \label{fig:real-livepro-cases}
\end{figure}

\begin{figure}[!ht]
  \centering
  \includegraphics[width=\textwidth]{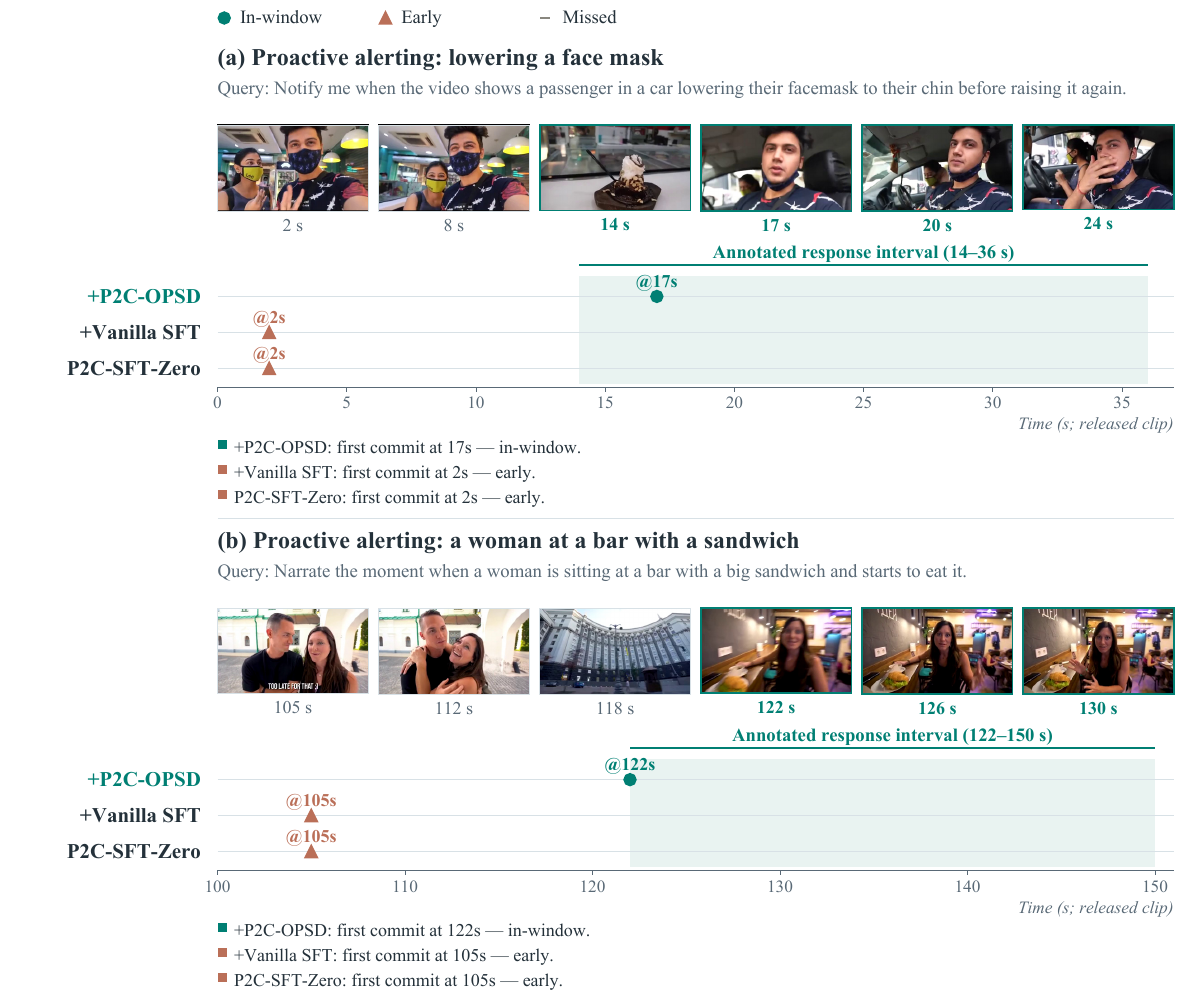}
  \caption{First commitments on Omni-MMI PA. We poll each controller once per second using its own action history. The annotated intervals span 14--36\,s in (a) and 122--150\,s in (b). Times are relative to the released clips. This evaluation stops at the first \commit{} without generating answer text.}
  \label{fig:real-pa-cases}
\end{figure}

\begin{figure}[!ht]
  \centering
  \includegraphics[width=\textwidth]{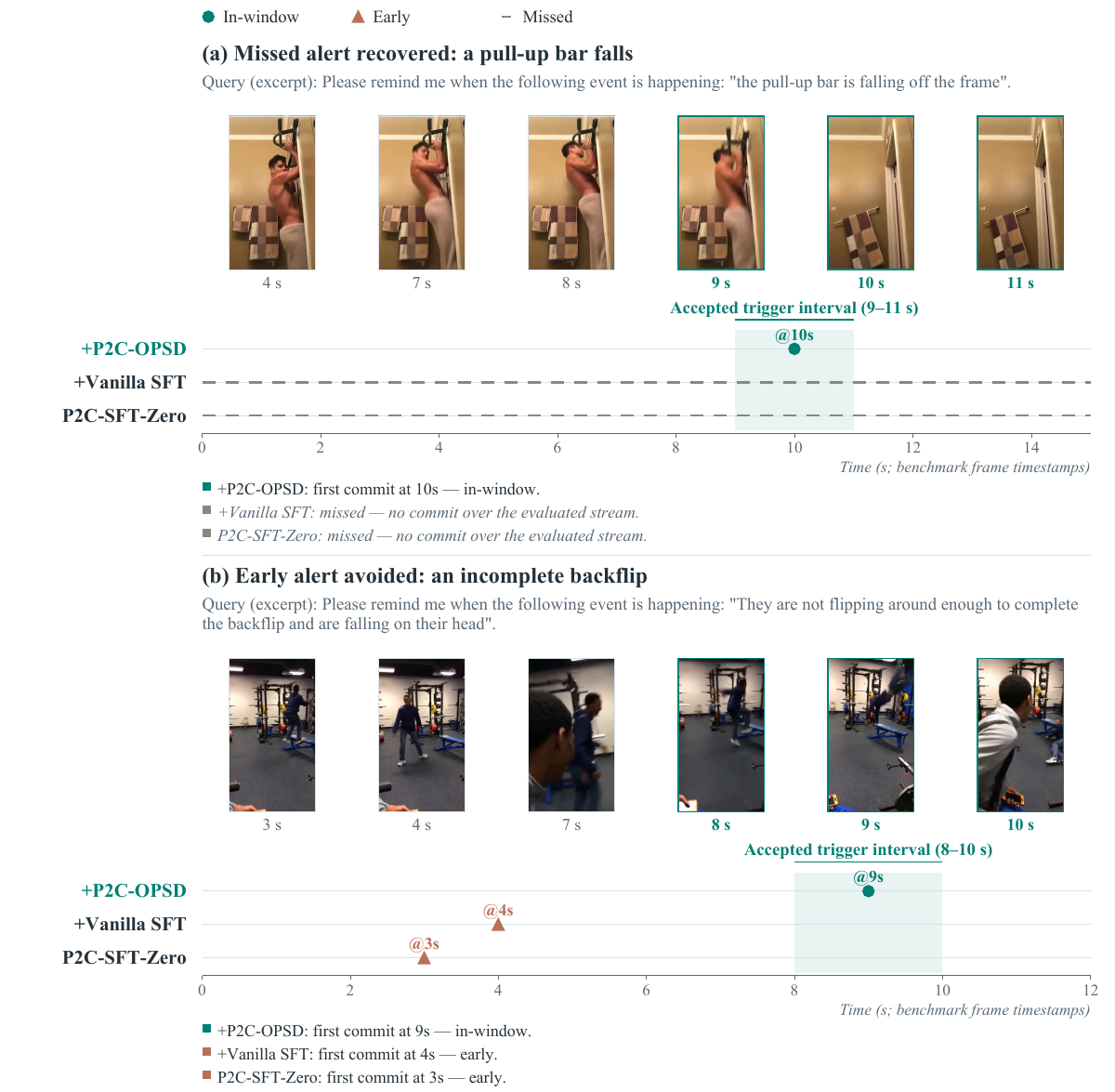}
  \caption{First commitments on continuous IPI-PT. Each shaded band extends one second on either side of the annotated trigger. A dashed line denotes silence throughout the evaluated stream. We poll once per second and stop at the first \commit{}. Queries omit the shared output-format instruction.}
  \label{fig:real-ipi-cases}
\end{figure}

Figures~\ref{fig:real-livepro-cases}--\ref{fig:real-ipi-cases} follow the same request across three controllers. The figures abbreviate the initial P2C-SFT-Zero-4B checkpoint as \emph{P2C-SFT-Zero}. The rows marked \emph{+Vanilla SFT} and \emph{+P2C-OPSD} show the two 200-update continuations in Table~\ref{tab:main}. Shading marks the interval in which the first response counts as timely.

\paragraph{LiveProBench.}
In Figure~\ref{fig:real-livepro-cases}(a), the Worker produces the same handwashing alert for all three controllers. Vanilla SFT and P2C-OPSD both prepare at 2\,s. Given identical frames and action histories at 3\,s, Vanilla SFT commits while P2C-OPSD maintains preparation. P2C-OPSD then cancels at 4\,s, waits at 5\,s, and commits directly at 6\,s. Only its alert falls within the 5--7\,s window.

The latte example in Figure~\ref{fig:real-livepro-cases}(b) shows a gain shared by both continuations. The initial controller misses the alert, while both continuations respond at 6\,s.

\clearpage
\paragraph{Omni-MMI Proactive Alerting.}
Figure~\ref{fig:real-pa-cases} shows two of the 18 premature Vanilla SFT alerts that P2C-OPSD corrects in Section~\ref{sec:results}. Both SFT controllers commit at 2\,s for the mask and at 105\,s for the sandwich. P2C-OPSD commits at 17\,s and 122\,s, respectively. Applying the best common delay of 7\,s to Vanilla SFT would move the alerts to 9\,s and 112\,s. Both would still precede their windows, which open at 14\,s and 122\,s.

\clearpage
\paragraph{IPI Proactive Timing.}
In Figure~\ref{fig:real-ipi-cases}(a), neither SFT controller commits during the stream. P2C-OPSD commits at 10\,s as the pull-up bar falls. In (b), the initial controller and Vanilla SFT commit at 3\,s and 4\,s, respectively. P2C-OPSD waits until the annotated trigger at 9\,s. These are two of the 35 corrections on continuous IPI-PT. The net gain is eight requests because 27 previously timely responses fall outside the scoring window or are missed.

\end{document}